\pdfoutput=1
\PassOptionsToPackage{dvipsnames,table}{xcolor}
\documentclass[10pt,twocolumn,letterpaper]{article}

\usepackage[T1]{fontenc}
\usepackage[utf8]{inputenc}
\usepackage{times}
\usepackage{microtype}
\usepackage[letterpaper,textwidth=6.875in,textheight=8.875in,columnsep=0.3125in,
            hcentering,top=1in,headheight=0pt,headsep=0pt,footskip=0.42in]{geometry}
\usepackage{etoolbox}
\usepackage{xcolor}
\usepackage{graphicx}
\usepackage{amsmath,amssymb}
\usepackage{booktabs}
\usepackage[numbers,sort&compress]{natbib}
\usepackage[hyphens]{url}
\usepackage{titlesec}
\titleformat{\section}{\large\bfseries\raggedright}{\thesection.}{0.5em}{}
\titleformat{\subsection}{\normalsize\bfseries\raggedright}{\thesubsection.}{0.5em}{}
\titleformat{\subsubsection}{\normalsize\bfseries\raggedright}{\thesubsubsection.}{0.5em}{}
\titlespacing*{\section}{0pt}{10pt plus 2pt minus 2pt}{7pt}
\titlespacing*{\subsection}{0pt}{8pt plus 2pt minus 2pt}{5pt}
\titlespacing*{\subsubsection}{0pt}{6pt plus 2pt minus 2pt}{3pt}

\usepackage[format=plain,labelsep=period,font=footnotesize,labelfont=bf]{caption}
\usepackage[labelformat=simple,font=footnotesize,skip=3pt]{subcaption}
\let\given\givenbase

\usepackage{calc}

\colorlet{highlight}{BurntOrange!15}

\usepackage[most]{tcolorbox}
\newtcolorbox{findingbox}[1][]{
  colback=highlight,
  colframe=highlight,
  boxrule=0.5pt,
  arc=4pt,
  left=3pt,
  right=3pt,
  top=3pt,
  bottom=3pt,
  fonttitle=\bfseries,
  coltitle=black,
  enhanced,
  title=#1
}

\usepackage{tabularray}
\UseTblrLibrary{booktabs}
\usepackage{array}

\makeatletter
\patchcmd{\NAT@test}{\else \NAT@nm}{\else \NAT@nmfmt{\NAT@nm}}{}{}

\DeclareRobustCommand\citepos
  {\begingroup
   \let\NAT@nmfmt\NAT@posfmt%
   \NAT@swafalse\let\NAT@ctype\z@\NAT@partrue
   \@ifstar{\NAT@fulltrue\NAT@citetp}{\NAT@fullfalse\NAT@citetp}}

\let\NAT@orig@nmfmt\NAT@nmfmt
\def\NAT@posfmt#1{\NAT@orig@nmfmt{#1's}}
\makeatother

\newcommand{\diffsize}{\tiny}
\newcommand{\difftie}{\textcolor{black!45}{\diffsize--}}

\makeatletter
\newcommand{\diffabs}[1]{\diff@abs#1\@nil}
\def\diff@abs#1#2\@nil{\ifx-#1#2\else#1#2\fi}
\makeatother

\newcommand{\diffcore}[3]{\textcolor{#2}{\diffsize$#1$#3}}

\newcommand{\diffraw}[1]{%
  \ifdim\fpeval{#1}pt>0pt
    \diffcore{\uparrow}{green!65!black}{\diffabs{#1}}%
  \else\ifdim\fpeval{#1}pt<0pt
    \diffcore{\downarrow}{red!65!black}{\diffabs{#1}}%
  \else\difftie
  \fi\fi
}

\newcommand{\diffrev}[1]{%
  \ifdim\fpeval{#1}pt>0pt
    \diffcore{\uparrow}{red!65!black}{\diffabs{#1}}%
  \else\ifdim\fpeval{#1}pt<0pt
    \diffcore{\downarrow}{green!65!black}{\diffabs{#1}}%
  \else\difftie
  \fi\fi
}

\newlength{\numwd}
\newlength{\diffwd}

\newcommand{\setdiffwidths}[1][-8.8]{%
  \settowidth{\numwd}{\textbf{88.8}}%
  \settowidth{\diffwd}{\,\diffraw{#1}}%
}

\newcommand{\setdiffwidthsat}[2][-8.8]{%
  \begingroup #2\setdiffwidths[#1]%
  \global\numwd=\numwd \global\diffwd=\diffwd \endgroup}

\setdiffwidths

\newcommand{\val}[2]{\makebox[\numwd][r]{#1}\makebox[\diffwd][l]{\,\diffraw{#2}}}
\newcommand{\valr}[2]{\makebox[\numwd][r]{#1}\makebox[\diffwd][l]{\,\diffrev{#2}}}
\newcommand{\valn}[1]{\makebox[\numwd][r]{#1}\makebox[\diffwd][l]{}}

\usepackage{hyperref}
\hypersetup{
  colorlinks,
  linkcolor = BrickRed,
  citecolor = RoyalBlue,
  urlcolor  = WildStrawberry,
  pdftitle  = {When Where Obscures What: Positional Shortcuts in Masked Image Modeling},
  pdfauthor = {Gabriel Y. Arteaga, Marius Aasan, Athinoulla Konstantinou, Martine Hjelkrem-Tan, Thalles Silva, Michael Kampffmeyer, Ad\'in Ram\'irez Rivera},
}

\title{\Large\bfseries When Where Obscures What: Positional Shortcuts in Masked Image Modeling}

\author{%
  \normalsize Gabriel Y.~Arteaga$^{1}$ \quad Marius Aasan$^{1}$ \quad
  Athinoulla Konstantinou$^{2}$ \quad Martine Hjelkrem-Tan$^{1}$\\
  \normalsize Thalles Silva$^{3}$ \quad Michael Kampffmeyer$^{4}$ \quad
  Ad\'in Ram\'irez Rivera$^{1}$\\[6pt]
  \normalsize $^{1}$University of Oslo \quad $^{2}$University of Aberdeen \quad
  $^{3}$University of Campinas \quad $^{4}$UiT The Arctic University of Norway}
\date{}

\begin{document}

\maketitle
\begin{abstract}
Masked image modeling trains visual representations by predicting teacher features at hidden patch locations, but absolute position offers a shortcut that does not require visual content. We show that this shortcut shapes prototype assignments in state-of-the-art self-supervised learning paradigms and influences how the prototype vocabulary is learned. To address this, we introduce a training-time intervention that learns a low-dimensional positional subspace and suppresses its contribution to teacher targets. This reduces positional shortcut learning without restricting the model's access to spatial information. The resulting representations improve semantic and geometric correspondence across viewpoint changes, avoiding the tradeoff observed with post-hoc positional suppression. Controlled translation experiments further reveal that post-hoc suppression leaves correspondences sensitive to absolute position, whereas our approach substantially improves robustness.
\end{abstract}

\section{Introduction}
Masked image modeling (MIM) has become an important ingredient in self-supervised visual representation learning~\citep{zhou2022ibot,oquab2024dinov2}.
Modern models learn through a \textit{fill-in-the-blanks} game, some patches are hidden and the student is asked to predict the corresponding teacher representations.
The hope is that the student will learn something meaningful about the image and its contents.
But there's a catch.
Even when the visual content is hidden, student and teacher both know exactly \textit{where} each patch belongs.
And neural networks are shameless opportunists: offer them a shortcut and they will take it.
If position already explains part of the teacher's answer, why learn that part from visual content?

Recent work has found substantial positional structure in the patch representations of pretrained models~\citep{hjelkremtan2026suppressing,venkataramanan2026franca,cuttano2026insid3}, motivating methods that suppress these components after training.
Yet their presence in the final representation tells us little about their role during learning.
Is positional information merely retained during pretraining, or does the learning objective reward its use as a shortcut?
This distinction is quite important, as removing an unwanted component from a learned representation is not necessarily equivalent to learning without the incentive to encode it.
\textit{If the objective rewards position, reducing that reward should change what the model learns}.

\begin{figure*}[t]
    \centering
    \includegraphics[width=\linewidth]{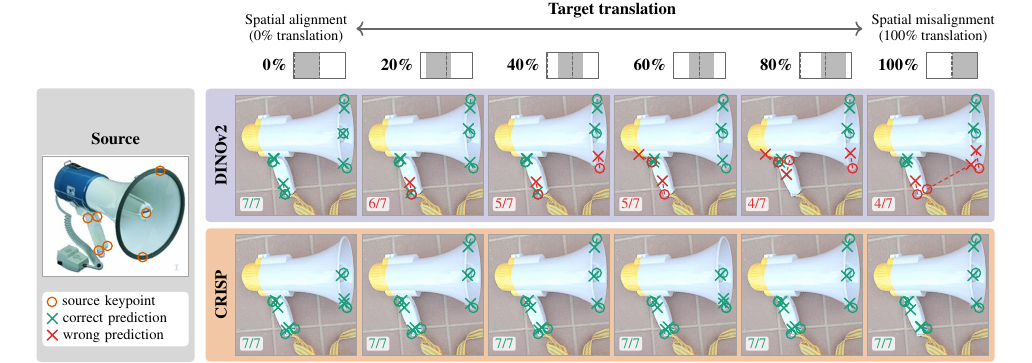}
    \caption{\textbf{Removing positional shortcuts improves correspondence robustness}. We keep the source fixed and progressively translate the target while preserving its visual content and scale. As spatial alignment is disrupted, DINOv2's correct correspondences decrease from 7/7 to 4/7, whereas CRISP maintains 7/7 correct correspondences across the full translation range.}
    \label{fig:teaser_crisp}
\end{figure*}

\begin{figure}[tb]
    \includegraphics[width=\linewidth]{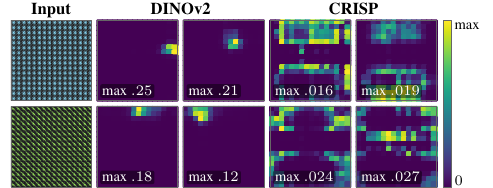}
    \caption{\textbf{Spatial distribution of prototype assignments.} For each input image and model, we select the two prototypes with the highest total assignment probability across patch locations. Each spatial distribution is normalized to sum to one. Despite identical patch content, DINOv2 exhibits strongly localized assignments, whereas CRISP distributes them more uniformly.}
    \label{fig:pos_heatmaps}
\end{figure}

We introduce Coordinate Registers for Inducing Semantic Patches (CRISP), which aims to discourage models from learning positional shortcuts with MIM.
Our approach learns a low-dimensional subspace predictive of patch coordinates and suppresses its contribution to the teacher targets used for masked patch prediction.
The model retains positional information, while we reduce the reward for reproducing that specific information. This seemingly modest intervention has interesting consequences.
Even when patch content is held fixed, DINOv2's prototype assignments depend strongly on absolute location (Figure~\ref{fig:pos_heatmaps}).
We further find that reducing the positional incentive leads to fewer distinct prototypes being learned.
In visual correspondence, position can help when views align, but mislead when they do not.
CRISP remains robust to simple translations that degrade DINOv2's correspondences~(Figure~\ref{fig:teaser_crisp}), even after post-hoc suppression.

Our contributions are as follows: \textbf{(i)}~We introduce CRISP, a pretraining intervention that reduces positional shortcut learning without restricting the model's access to spatial information.
\textbf{(ii)}~We demonstrate that absolute position shapes DINOv2's patch-level supervision and that reducing positional dependence changes prototype organization and the resulting representations.
\textbf{(iii)}~We show that CRISP improves semantic and geometric correspondence across viewpoint changes, avoiding the systematic tradeoff between closely aligned and substantially different views observed with post-hoc positional suppression.
\textbf{(iv)}~Through controlled spatial translations, we demonstrate that suppressing positional information after pretraining does not necessarily eliminate its influence on correspondence, whereas CRISP substantially improves robustness to absolute displacement.

\section{Related Work\protect\footnote{Extended related work is provided in Appendix~\ref{app:related_work}.}}
\paragraph{Positional Entanglement.}
\citet{hjelkremtan2026suppressing} show that SSL methods employing masked image modeling objectives, including DINOv2~\citep{oquab2024dinov2}, DINOv3~\citep{simeoni2025dinov3}, iBOT~\citep{zhou2022ibot}, I-JEPA~\citep{assran2023self}, and MAE~\citep{he2022masked}, exhibit strong positional bias in their final patch representations, irrespective of whether they use additive or rotary positional embeddings~\citep{su2024roformer}.
They introduce a Semantic Invariance (SI) score to identify principal directions that respond similarly to semantic and non-semantic inputs, and propose SOAP, a post-hoc projection that suppresses directions with high SI scores.
Similarly, \citet{cuttano2026insid3} identify a low-dimensional positional
subspace in DINOv3 features from a low-semantic-content noise image and suppress it by projecting patch features onto its orthogonal complement.
\citet{venkataramanan2026franca} further show, through spatial entropy analysis of $k$-means clusters, that DINOv2 patch features frequently cluster according to absolute image location. They propose RASA, another post-hoc procedure that learns directions predictive of patch coordinates and iteratively removes their projection from the patch representations. In contrast to these post-hoc analyses, we study positional entanglement during \textit{pretraining} and ask how representation learning changes when position is no longer rewarded by the patch-level objective.

Beyond these post-hoc approaches, prior work has also sought to reduce positional dependence during pretraining.
\citet{darcet2025cluster} mitigate positional collapse in CAPI by applying Sinkhorn--Knopp separately at each spatial location, enforcing balanced cluster assignments across positions.
However, \citet{hjelkremtan2026suppressing} find that substantial positional artifacts remain in CAPI's patch representations, demonstrating that this assignment-balancing strategy does not fully resolve positional entanglement.
\citet{bar2024stochastic} instead address spatial uncertainty in I-JEPA by introducing stochastic positional embeddings for masked tokens.
CRISP differs in that it leaves positional information readily available to the network, while using coordinate registers to identify and suppress the positional component of the teacher patch representations used for supervision.
This allows us to study the effect of removing the positional incentive during pretraining without imposing position-wise constraints on cluster assignments or perturbing the positional embeddings of masked tokens.

\section{Method: CRISP}
CRISP modifies the supervisory signal used in masked patch prediction while preserving the network's access to spatial information.
Two learnable coordinate registers identify a low-dimensional subspace predictive of patch location.
We suppress this component from the teacher representations before constructing the patch targets, reducing the incentive to reproduce absolute position.
\begin{figure*}[tb]
    \centering
    \includegraphics[width=\linewidth]{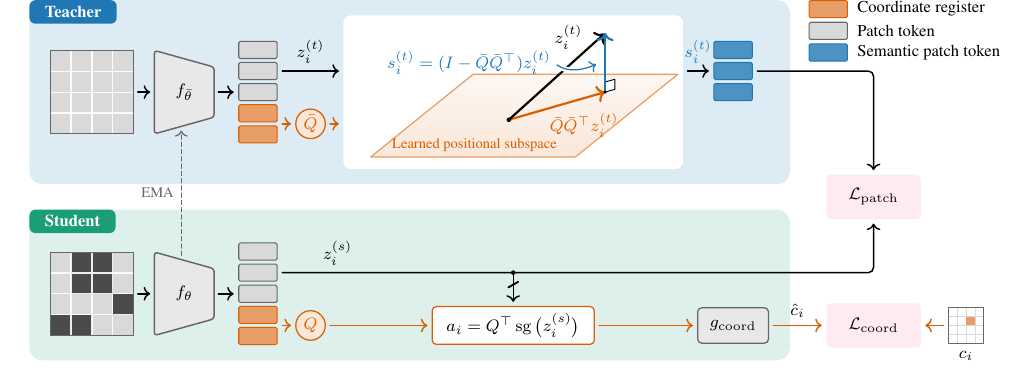}
    \caption{\textbf{CRISP Pipeline:} Two learnable coordinate registers are prepended to the ViT input sequence.
    In the student and teacher, their resulting output representations are orthonormalized into $Q$ and $\bar{Q}$, respectively, each defining a learned positional subspace.
    The teacher projects each patch token onto the orthogonal complement of $\bar{Q}$, giving $s_i^{(t)} = (I - \bar{Q}\bar{Q}^{\top}) z_i^{(t)}$, and uses the resulting semantic token as the target for $\mathcal{L}_{\mathrm{patch}}$.
    In the student, $g_{\mathrm{coord}}$ regresses the patch location $c_i$ from $a_i = Q^{\top}\mathrm{sg}(z_i^{(s)})$.
This trains $Q$ to capture position without rewarding the patch tokens for encoding it.}
    \label{fig:crisp_pipeline}
\end{figure*}

\noindent\textbf{Preliminaries.}
Given an image $x$, a student encoder $f_\theta$ and an EMA teacher $f_{\bar{\theta}}$ produce $N$ patch representations $z_i^{(s)}, z_i^{(t)} \in \mathbb{R}^d$, respectively, for $i=1,\dots,N$.
The student is trained to predict targets derived from the corresponding teacher representations using the patch-level objective of the underlying self-supervised learning framework.

\subsection{Learning a Positional Subspace}
\label{sec:learning_pos}
Prior analyses show that positional variation in patch representations is largely low dimensional, with dominant directions exhibiting clear horizontal and vertical structure~\citep{hjelkremtan2026suppressing}. Motivated by this observation, we prepend two learnable coordinate registers to the input token sequences of both the student and EMA teacher.
Their resulting output representations in the student, $r_1, r_2 \in \mathbb{R}^d$, are then orthonormalized using Gram--Schmidt to obtain distinct basis directions for the learned positional subspace:
\begin{equation}
q_1=\frac{r_1}{\|r_1\|_2}, \qquad
q_2=
\frac{r_2-\langle r_2,q_1\rangle q_1}
{\|r_2-\langle r_2,q_1\rangle q_1\|_2},
\label{eq:gram-schmidt}
\end{equation}
giving $Q=[q_1,q_2]\in\mathbb{R}^{d\times2}$, which defines the learned
positional subspace.
For each student patch token $z_i^{(s)}$, we extract its positional coefficients within this
subspace as
\begin{equation}
a_i = Q^{\top} \mathrm{sg}(z_i^{(s)}) \in \mathbb{R}^2,
\end{equation}
where $\mathrm{sg}(\cdot)$ denotes the stop-gradient operator, preventing the coordinate objective from directly incentivizing the patch representations to encode positional information.
A lightweight predictor $g_{\mathrm{coord}}\colon\mathbb{R}^2\rightarrow\mathbb{R}^2$ is then trained to map the standardized\footnote{Each of the two positional coefficients is standardized per image to zero mean and unit variance over the $N$ patch tokens.} positional coefficients $a_i$ to the normalized patch location
\begin{equation}
c_i =
\left(\frac{y_i}{H-1},\frac{x_i}{W-1}\right),
\end{equation}
where $(y_i, x_i)$ are the row and column indices of patch $i$ on the $H \times W$ patch grid. We minimize
\begin{equation}
\mathcal{L}_{\mathrm{coord}}
=
\frac{1}{N}\sum_{i=1}^N
\ell\!\left(g_{\mathrm{coord}}(a_i),c_i\right),
\label{eq:coord_loss}
\end{equation}
where $\ell$ is the smooth-$L_1$ loss applied to the two coordinate
dimensions. We apply this objective to
all student patch tokens in the global views. This encourages $Q$ to capture positional information present in the patch representations.

\subsection{Removing the Positional Incentive}
\label{sec:remove_pos}
Learning the positional subspace alone does not alter the supervision received by the student.
If the original teacher patch representations are used as targets, the student remains rewarded for reproducing their positional component.
We, therefore, suppress this component by projecting each teacher patch token onto the orthogonal complement of the learned positional subspace.
We refer to the resulting position-suppressed representation as a
\emph{semantic token}:
\begin{equation}
s_i^{(t)} = \left(I-\bar{Q}\bar{Q}^\top\right)z_i^{(t)},
\label{eq:semantic-token}
\end{equation}
where $\bar{Q}$ is obtained by applying Equation~\eqref{eq:gram-schmidt} to the teacher register outputs $\bar{r}_1, \bar{r}_2$.
By construction, $s_i^{(t)}$ retains components orthogonal to the learned
positional directions while suppressing the positional variation captured by
the coordinate registers. In this sense, it provides a target that places greater emphasis on non-positional content.
Because this intervention operates directly on the teacher representation, it is agnostic to how the underlying joint-embedding framework constructs its patch-level objective.
Rather than prescribing a particular form of supervision, CRISP replaces the original teacher patch representation $z_i^{(t)}$ with its semantic token $s_i^{(t)}$.
Let $\mathcal{L}_{\mathrm{patch}}$ denote the objective of the underlying framework and $\mathcal{I}$ its supervised patch indices:
\begin{equation}
\mathcal{L}_{\mathrm{patch}}^{\mathrm{CRISP}}
=
\frac{1}{|\mathcal{I}|}
\sum_{i\in\mathcal{I}}
\mathcal{L}_{\mathrm{patch}}
\!\left(z_i^{(s)},s_i^{(t)}\right).
\label{eq:crisp-patch-objective}
\end{equation}
This asymmetry is central to CRISP: positional information remains available to the network and can be captured by the coordinate registers, while the positional component identified by these registers no longer contributes to the teacher signal that the student is rewarded for reproducing.
The student is, therefore, less incentivized to rely on position as a shortcut and instead receives supervision that places greater emphasis on semantic content.

\section{Position Shapes Prototype Learning}
Having established an intervention that reduces the positional incentive during masked patch prediction, we first ask whether absolute patch location shapes the supervisory targets used during pretraining.
We choose DINOv2~\citep{oquab2024dinov2} for this purpose, as its prototype-based formulation of the patch-level objective provides a particularly interpretable view of this dependence: masked student tokens are trained to predict prototype assignments produced by the teacher, allowing us to directly measure how strongly these assignments depend on patch location.
\paragraph{Experimental Setup.}
We train CRISP with a ViT-B backbone on ImageNet-21k for 625k iterations, following \citet{venkataramanan2026franca}.
Our primary baseline is a publicly released DINOv2 checkpoint~\citep{venkataramanan2026franca}, trained under the same schedule with DINOv2's original prototype configuration.
We also evaluate Franca in Section~\ref{sec:consequences} as a secondary baseline, though its Matryoshka clustering limits direct comparability.
Unless otherwise stated, CRISP uses $8{,}192$ prototypes and DINOv2 uses $131{,}072$, as removing the positional incentive leads to training instability with DINOv2's original prototype configuration, as discussed in Section~\ref{sec:prototype_organization}.
For the 125k-iteration runs, we use a 20k-iteration warmup; only the unique-prototype ablation, Figure~\ref{fig:unique-protos}, disables KoLeo and uses $131{,}072$ prototypes for both models.
In addition, we evaluate two post-hoc methods in Section~\ref{sec:consequences}, both applied to DINOv2's final patch representations: RASA~\citep{venkataramanan2026franca}, which explicitly suppresses position by removing directions predictive of patch coordinates, and SOAP~\citep{hjelkremtan2026suppressing}, which uses Semantic Invariance (SI) scores to suppress non-semantic directions predominantly associated with position.
These provide a comparison between post-hoc suppression and CRISP's pretraining intervention. Implementation details are provided in Appendix~\ref{app:implementation_details}.
Additional downstream evaluations (Appendix~\ref{app:extended_results}) show that CRISP remains competitive with DINOv2 across a range of representation benchmarks.
Here, we focus on visual correspondence, where reliance on absolute positional cues can interfere with matching corresponding regions across images (Section~\ref{sec:consequences}).

\paragraph{Positional Dependence in Prototype Assignments.}
To isolate positional dependence from semantic content, we construct a diagnostic toy dataset in which each image consists of the same texture repeated across all $16\times16$ patch locations.
Visual content is therefore held constant throughout the spatial grid, such that a prototype assignment driven purely by content should exhibit no systematic preference for any particular location.

Figure~\ref{fig:pos_heatmaps} visualizes the spatial distribution of prototype assignments.
For each input image, we compute the assignment probabilities $p(k\given i)$, where $i$ denotes patch location and $k$ the assigned prototype, and select the two prototypes with the highest total probability mass across patch locations for each model.\footnote{Additional textures and their corresponding prototype assignments are shown in Appendix~\ref{app:position_heatmap}.}
Despite identical content across patch locations, DINOv2 concentrates prototype assignments within a localized region of the image.
In contrast, CRISP distributes its assignments substantially more uniformly across the spatial grid, consistent with the reduced positional incentive during training.

To quantify whether this dependence extends beyond the prototypes highlighted in Figure~\ref{fig:pos_heatmaps}, we measure the normalized mutual information\footnote{We use argmax assignments to avoid conflating positional dependence with the size of each model's prototype vocabulary and the sharpness of its assignments.} (NMI) between prototype assignment and patch location. DINOv2 exhibits an NMI of $0.88$, compared with $0.52$ for CRISP, showing that the positional dependence is reflected in the overall assignment structure rather than only in the top-2 prototypes highlighted in the heatmaps (Figure~\ref{fig:nmi}).
These results show that absolute position strongly shapes the prototype assignments used for patch-level supervision, indicating that the pretraining objective encourages reliance on position.

\begin{findingbox}[]
\textbf{Finding 1:} Absolute position shapes DINOv2's patch-level supervision. Even identical patch content receives location-dependent prototype assignments. CRISP substantially reduces this dependence.
\end{findingbox}

\subsection{Effects of Removing the Positional Incentive}
\label{sec:prototype_organization}

\begin{figure}[tb]
    \centering
    \includegraphics[width=\linewidth]{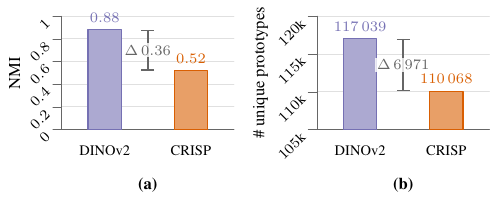}%
    {\phantomsubcaption\label{fig:nmi}}%
    {\phantomsubcaption\label{fig:unique-protos}}
    \caption{\textbf{(a)} Normalized mutual information (NMI) between the assigned prototype and the patch position.
    \textbf{(b)} Number of unique prototypes used at the end of training
    without KoLeo regularization.}
    \label{fig:placeholder}
\end{figure}

Having established that absolute position shapes DINOv2’s prototype assignments, we next examine how reducing this positional incentive affects training of the prototype vocabulary.
We find that naively applying CRISP with DINOv2's original prototype configuration leads to training collapse.
Interestingly, disabling the KoLeo regularizer~\citep{sablayrolles2019spreading} restores stable training, suggesting that removing the positional signal substantially alters the optimization of the prototype space.

Beyond its effect on training stability, removing the positional incentive may also change how the learned prototypes are organized. To examine this, we disable KoLeo for both models while retaining DINOv2's original vocabulary of $131{,}072$ prototypes.
Following prior analyses of prototype collapse~\citep{arteaga2026why,govindarajan2024partial}, we measure the number of unique prototypes\footnote{Prototypes separated by less than $\epsilon=0.025$ in cosine distance are counted as duplicates.} after 125k training iterations.
Without KoLeo, DINOv2 uses $117{,}039$ unique prototypes, whereas CRISP uses $110{,}068$, a reduction of approximately $7{,}000$~(Figure~\ref{fig:unique-protos}).
The reduction in prototype diversity suggests that positional cues may serve as stable anchors for prototype assignments.
We hypothesize that suppressing these cues makes optimization with a large prototype vocabulary more difficult, potentially explaining the observed training instability.
However, removing KoLeo degrades instance-level performance and is therefore not a desirable training configuration.
We consequently revisit DINOv2's prototype vocabulary size and find that reducing it from $131{,}072$ to $8{,}192$ restores stable CRISP pretraining while retaining KoLeo regularization and its benefits for instance-level performance.
We adopt this configuration for our main experiments, with the corresponding vocabulary-size ablations provided in Appendix~\ref{app:proto_ablations}.
\begin{figure}[tb]
    \centering
    \includegraphics[width=\linewidth]{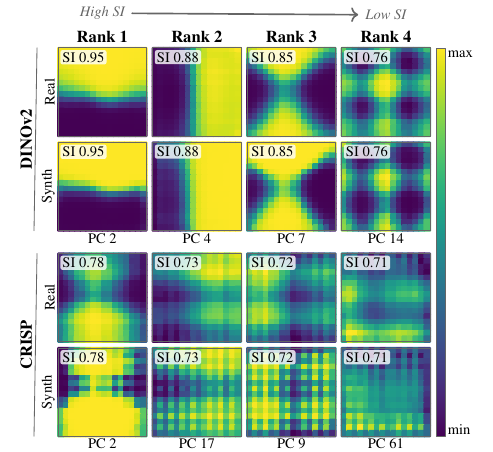}
    \caption{Cosine-similarity maps for the four Principal Components (PCs) with the highest Semantic Invariance (SI) scores on Synthetic (Synth) and ImageNet-1k (Real) datasets following \citepos{hjelkremtan2026suppressing} protocol.}
    \label{fig:soap_4_maps}
    \vspace{-2pt}
\end{figure}
\begin{table}[tb]
  \centering
  \caption{\textbf{Training dynamics.} ImageNet-1k $k$-NN accuracy and ADE20K
  in-context segmentation mIoU after 125k and 625k iterations.}
  \label{tab:scaling_table}
  \scriptsize
  \setlength{\tabcolsep}{4pt}
  \begin{tabular}{lccc}
    \toprule
    \textbf{Model} & \textbf{Iter.} & \textbf{IN1k} & \textbf{ADE20K} \\
    \midrule
    DINOv2 & 125k & 74.7 \phantom{\diffraw{-0.6}} & 26.8 \phantom{\diffraw{-0.8}} \\
    CRISP  & 125k & 74.1 \diffraw{-0.6}           & 26.0 \diffraw{-0.8}           \\
    \midrule
    DINOv2 & 625k & 77.4 \phantom{\diffraw{1.6}}  & 29.4 \phantom{\diffraw{2.0}}  \\
    \rowcolor{highlight}
    CRISP  & 625k & \textbf{79.0} \diffraw{1.6}   & \textbf{31.4} \diffraw{2.0}   \\
    \bottomrule
  \end{tabular}
  \vspace{-2pt}
\end{table}

We next examine how the effects of reducing the positional incentive evolve with continued pretraining.
Table~\ref{tab:scaling_table} compares DINOv2 and CRISP after 125k and 625k training iterations. At 125k iterations, CRISP trails DINOv2 by $0.6$ points in k-NN accuracy and $0.8$ mIoU in ADE20K in-context segmentation.
We hypothesize that this initial degradation arises because positional information provides reliable anchors for predicting masked patch targets, making the pretext task easier during early training when patch representations are less semantically informative.
With continued pretraining, however, this disadvantage disappears, with CRISP achieving higher performance in both evaluations at 625k iterations. One possible explanation is that prototypes become more semantically informative over training, reducing the benefit of positional anchors for predicting masked patches.

Finally, we examine whether reducing the positional incentive during pretraining reduces positional artifacts in the learned patch representations.
Following \citet{hjelkremtan2026suppressing}, we use the Semantic Invariance (SI) score to identify principal components that respond similarly to real and non-semantic synthetic images, indicating predominantly positional artifacts.
Figure~\ref{fig:soap_4_maps} visualizes the cosine similarity between the four highest SI-ranked principal components and the patch tokens across the spatial grid for both input types.
For DINOv2, the highest SI-ranked components occur at PCs 2, 4, 7, and 14, with the first two exhibiting pronounced top-to-bottom and left-to-right spatial patterns, respectively.
These patterns remain highly consistent between real images and non-semantic synthetic inputs, indicating that the positional structure is largely independent of image content.
Moreover, their high SI scores and early occurrence in the PCA ordering indicate that positional artifacts account for prominent directions of variation in DINOv2's patch representations.
In contrast, CRISP exhibits lower SI scores and substantially weaker spatial structure.
Together, these results show that reducing the positional incentive during pretraining makes positional artifacts less prominent among the dominant principal components of the learned patch representations.

\begin{figure}[tb]
    \centering
\includegraphics[width=\linewidth]{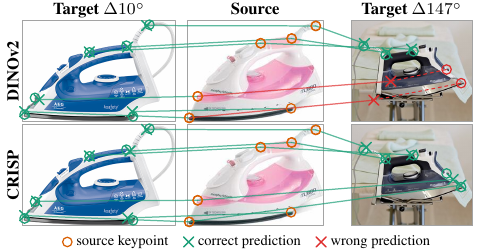}
    \caption{Qualitative example on SPair-71k~\citep{min2019spair} under small ($\Delta10^\circ$) and large ($\Delta147^\circ$) viewpoint changes. Under the larger viewpoint change, DINOv2 exhibits a bias toward the original image locations, whereas CRISP more accurately identifies the corresponding semantic keypoints.}
    \label{fig:sem_corr}
\end{figure}
\section{Consequences of Positional Shortcuts}
\label{sec:consequences}
We next investigate how positional shortcuts affect visual correspondence, particularly when corresponding regions occupy different image locations.
Figure~\ref{fig:sem_corr} illustrates how reliance on absolute image location can interfere with visual correspondence.
While DINOv2 produces accurate matches when views are closely aligned, some predictions remain biased toward the original image locations when the viewpoint changes.
CRISP instead more accurately identifies the corresponding semantic keypoints.
\begin{figure}[tb]
    \centering
    \includegraphics[width=\linewidth]{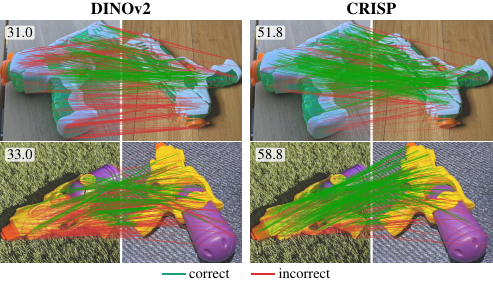}
    \caption{\textbf{Geometric correspondence on NAVI.} Qualitative comparison of DINOv2 and CRISP across two object pairs. Green and red lines indicate correct and incorrect correspondences, respectively. Inset values report recall$@$2cm.}
    \label{fig:navi_figure}
\end{figure}
\subsection{The Role of Position in Visual Correspondence}
\label{sec:role_pos}
To investigate how positional information affects correspondence under viewpoint changes, we evaluate on SPair-71k~\citep{min2019spair} and NAVI~\citep{jampani2023navi}, which measure semantic and geometric correspondence, respectively.
SPair-71k requires matching semantically corresponding keypoints between different instances of the same object category, as illustrated in Figure~\ref{fig:sem_corr}.
We report Percentage of Correct Keypoints (PCK@0.10), where a prediction is considered correct if its distance from the ground-truth keypoint is within $10\%$ of the longest side of the target object's bounding box.
We evaluate across three viewpoint categories, vp0, vp1, and vp2, representing progressively larger viewpoint differences.
NAVI instead evaluates dense geometric correspondence between different views of the same physical object, as illustrated in Figure~\ref{fig:navi_figure}.
We report recall@2cm, measuring the proportion of correspondences recovered within a $2$ cm threshold in 3D, and stratify results by relative camera rotation.

Table~\ref{tab:viewpoint_robustness} reveals a clear tradeoff when positional information is suppressed \textit{post-hoc}.
On SPair-71k, applying RASA or SOAP to DINOv2 reduces correspondence accuracy under small viewpoint changes, but improves it as viewpoint differences increase.
The same pattern emerges on NAVI, where suppressing positional information degrades geometric correspondence when views remain closely aligned, but improves performance under larger viewpoint changes.
The degradation under small viewpoint changes suggests that some of DINOv2's correct correspondences benefit from positional alignment rather than semantic similarity alone.
When corresponding regions occupy similar image locations, positional cues can reinforce correct matches, but may instead favor incorrect correspondences when spatial alignment is disrupted.
Consistent with this interpretation, RASA and SOAP improve correspondence under larger viewpoint changes at the expense of closely aligned views, suggesting that positional information can both facilitate and interfere with matching.

CRISP exhibits a different pattern.
On SPair-71k, it improves semantic correspondence across all evaluated viewpoint categories, while on NAVI it achieves higher overall geometric correspondence performance.
Unlike post-hoc suppression, which exhibits a tradeoff between small and large viewpoint changes, CRISP provides broader improvements across the evaluated correspondence tasks without the same systematic tradeoff.
Together, these results suggest that reducing the positional incentive during pretraining can improve correspondence across different viewpoint conditions.

\begin{table}[tb]
\footnotesize
\setdiffwidthsat{\scriptsize}
\centering
\caption{\textbf{Correspondence under increasing viewpoint variation.}
SPair-71k reports PCK@0.10 and NAVI recall@2cm; viewpoint variation increases
from left to right. NAVI bins are viewpoint angle ranges in degrees.
Deltas are relative to DINOv2.}
\label{tab:viewpoint_robustness}
\resizebox{\linewidth}{!}{%
\begin{tblr}{
  colspec={l ccc cccc},
  cells={font=\scriptsize},
  row{1-2}={font=\scriptsize},
  colsep=1.5pt,
  column{1}={leftsep=0pt},
  column{Z}={rightsep=0pt},
  stretch=0,
  column{4}={rightsep=4pt},
  column{5}={leftsep=4pt},
  row{7}={bg=highlight},
}
\toprule
 & \SetCell[c=3]{c} \textsc{Semantic (SPair-71k)} & &
 & \SetCell[c=4]{c} \textsc{Geometric (NAVI)} & & & \\
\cmidrule[lr]{2-4}
\cmidrule[lr]{5-8}
\textsc{Method}
& \textsc{vp0}
& \textsc{vp1}
& \textsc{vp2}
& \textsc{0--30}
& \textsc{30--60}
& \textsc{60--90}
& \textsc{90--120} \\
\midrule
DINOv2
& \valn{42.2} & \valn{38.2} & \valn{36.9}
& \valn{91.2} & \valn{60.8} & \valn{36.3} & \valn{22.5} \\
 + RASA
& \val{41.0}{-1.2} & \val{40.1}{1.9} & \val{40.4}{3.5}
& \val{89.6}{-1.6} & \val{59.6}{-1.2} & \val{36.6}{0.3} & \val{24.6}{2.1} \\
 + SOAP
& \val{40.6}{-1.6} & \val{\underline{40.3}}{2.1} & \val{\underline{41.2}}{4.3}
& \val{89.3}{-1.9} & \val{59.6}{-1.2} & \val{36.6}{0.3} & \val{\underline{25.0}}{2.5} \\
Franca
& \val{\textbf{44.2}}{2.0} & \val{40.3}{2.1} & \val{39.1}{2.2}
& \val{\textbf{92.6}}{1.4} & \val{\underline{61.7}}{0.9} & \val{\underline{36.7}}{0.4} & \val{23.5}{1.0} \\
CRISP
& \val{\underline{43.1}}{0.9} & \val{\textbf{41.6}}{3.4} & \val{\textbf{41.8}}{4.9}
& \val{\underline{91.5}}{0.3} & \val{\textbf{63.7}}{2.9} & \val{\textbf{39.5}}{3.2} & \val{\textbf{26.3}}{3.8} \\
\bottomrule
\end{tblr}
}
\vspace{2pt}
\end{table}

\begin{findingbox}[]
\textbf{Finding 2:} Post-hoc positional suppression trades accuracy on aligned
views for improved correspondence under larger viewpoint changes. CRISP improves semantic and geometric correspondence across every evaluated viewpoint bin relative to DINOv2.
\end{findingbox}
\begin{figure}[tb]
    \centering
    \includegraphics[width=\linewidth]{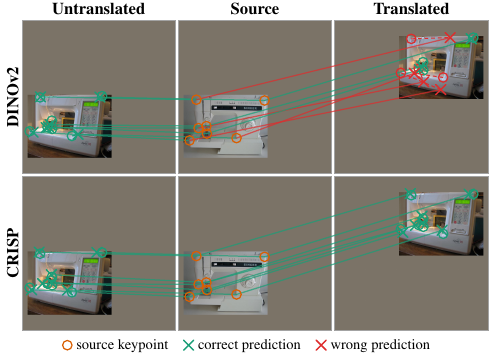}
    \caption{ Qualitative example from our controlled translation experiment.
The source image remains fixed while the target is translated without changing
its appearance or scale; for visualization, we show a cropped region of the full canvas. DINOv2 correspondences deteriorate after translation, whereas
CRISP remains substantially more robust.}
    \label{fig:translation_a}
\end{figure}
\subsection{Limitations of Post-hoc Positional Suppression}
\label{sec:post_hoc_limit}
The preceding results show that suppressing positional information \textit{post-hoc} can improve correspondence under larger viewpoint changes.
However, natural correspondence benchmarks do not allow us to isolate the effect of absolute image position, as changes in viewpoint and appearance may also affect correspondence.
Furthermore, existing post-hoc methods suppress positional information only from the final patch representations.
Positional information may still influence how features are learned in intermediate layers, leaving correspondences sensitive to absolute image location even after post-hoc suppression.
To investigate this, we construct a controlled translation experiment that varies absolute image location independently of viewpoint and appearance.

We construct a $1260 \times 1260$ canvas in which source and target images are initially placed within the same centered $420 \times 420$ content box.
This defines a reference condition where the images occupy the same absolute spatial region.
We then keep the source fixed and translate only the target in multiple directions and by increasing magnitudes, without changing its appearance or scale.
This allows us to examine the effect of spatial displacement while keeping the visual content and relative viewpoint of the image pair unchanged.
We evaluate using the Semantic Object Correspondence (SOC) task from SOCO~\citep{dunkel2026soco}, which requires matching corresponding semantic keypoints while preserving their geometric placement within the object.

\begin{figure}[tb]
    \centering
    \includegraphics[width=\linewidth]{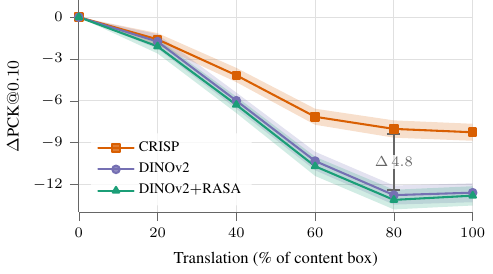}
    \caption{Translation robustness on SOCO's semantic object correspondence (SOC) benchmark. We report the change in PCK$@$0.10 as the target is increasingly translated over the canvas. $\Delta$PCK is measured relative to the untranslated target, with values closer to zero indicating greater robustness to absolute position.}
    \label{fig:translation_b}
\end{figure}

Figure~\ref{fig:translation_a} illustrates this procedure using a diagonal translation, showing only the top-right quadrant of the full canvas for visualization.
The qualitative example shows that DINOv2 produces more incorrect correspondences after translation, whereas CRISP maintains accurate matches despite spatial displacement.
To measure positional robustness, we report the change ($\Delta$) in PCK@0.10 relative to the untranslated reference condition (Figure~\ref{fig:translation_b}), with larger decreases indicating greater sensitivity to spatial displacement.
At each magnitude, we average accuracy over the four axis-aligned directions.

As the magnitude of the target translation increases, DINOv2 exhibits progressively greater degradation in correspondence performance.
DINOv2 with RASA exhibits nearly identical degradation, even though RASA suppresses positional information from the final patch representations.
One possible explanation is that positional information also influences intermediate representations during pretraining, shaping the learned features in ways that cannot be fully reversed by suppressing positional components from the final patch representations.
In contrast, CRISP exhibits a much smaller drop in correspondence performance as translation magnitude increases.
This suggests that reducing the positional incentive during pretraining encourages the model to rely more on semantic information than on absolute positional cues when establishing correspondences.
Together, these results suggest that suppressing positional information from the final patch representations does not necessarily eliminate sensitivity to absolute image location. In contrast, CRISP exhibits greater robustness to spatial displacement in this controlled setting.

\begin{findingbox}[]
    \textbf{Finding 3:} DINOv2 and DINOv2+RASA exhibit nearly identical degradation under controlled spatial translation, while CRISP remains substantially more robust.
    Post-hoc suppression of positional information does not fully remove the positional sensitivity from pretraining.
\end{findingbox}
\begin{figure}[tb]
    \centering
    \includegraphics[width=\linewidth]{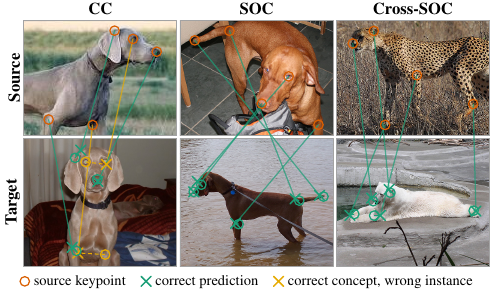}
    \caption{Example CRISP matches for the three SOCO tasks. CC allows matches between keypoints of the same concept (e.g., either eye), while SOC requires the same keypoint (e.g., right eye). Cross-SOC extends SOC across categories. Yellow matches are valid under CC but not SOC.}
    \label{fig:soco_examples}
\end{figure}
\subsection{The Limits of Reducing Positional Dependence}
\label{sec:positional_limitation}
The preceding experiments show that reducing the positional incentive improves visual correspondence across different viewpoint conditions.
However, these improvements do not necessarily imply a better ability to distinguish semantically similar parts based on their object-relative positions.
To investigate this distinction, we evaluate on SOCO, which defines three correspondence tasks with different requirements, illustrated in Figure~\ref{fig:soco_examples}.
In the dog examples, Concept Correspondence (CC) allows matching either eye, as both belong to the same semantic concept.
In contrast, Semantic Object Correspondence (SOC) requires matching the corresponding eye instance, such as the right eye rather than the left.
Thus, a match can be correct under CC but incorrect under SOC, as highlighted by the yellow correspondences in Figure~\ref{fig:soco_examples}.
Cross-SOC extends this instance-level requirement across object categories.

Table~\ref{tab:soco_viewpoint} shows that CRISP improves correspondence across CC, SOC, and Cross-SOC, demonstrating that the benefits extend beyond concept-level matching to tasks requiring correspondence between specific keypoints.
These results suggest that reducing the positional incentive during pretraining can benefit tasks with different semantic and spatial correspondence requirements.

However, the distinction between CC and SOC reveals an important limitation.
Although CRISP achieves higher correspondence performance on both tasks, the relative decrease in performance from CC to SOC remains similar to that of DINOv2.
Thus, reducing positional dependence improves the ability to establish semantic correspondences, but does not substantially reduce the additional difficulty of distinguishing semantically similar keypoints according to their object-relative spatial relationships.
This suggests that the correspondence improvements do not necessarily translate into a comparable improvement in distinguishing semantically similar parts by their object-relative positions.
Reducing the incentive to rely on absolute position therefore improves semantic correspondence, particularly under substantial viewpoint changes, but is not sufficient to resolve the challenges of object-relative spatial discrimination.

\begin{table}[tb]
\centering
\setdiffwidthsat{\footnotesize}
\caption{Semantic correspondence (PCK@0.10) stratified by relative viewpoint
difference, on CC, SOC and Cross-SOC\@. \emph{Avg} first computes PCK within each
viewpoint bin and then gives all six bins equal weight. Deltas are relative to
DINOv2 within each benchmark.}
\label{tab:soco_viewpoint}
\resizebox{\linewidth}{!}{%
\begin{tblr}{
  colspec={l cccccc c},
  cells={font=\footnotesize},
  colsep=2.5pt,
  rowsep=2pt,
  stretch=0,
  row{8,14,20}={bg=highlight},
  column{8}={leftsep=5pt},
  row{3,9,15}={bg=black!5},
}
\toprule
& \SetCell[c=6]{c} \textsc{Relative viewpoint difference} ($^\circ$) & & & & & & \\
\cmidrule[lr]{2-7}
\textsc{Model}
& 0--30 & 30--60 & 60--90 & 90--120 & 120--150 & 150--180
& Avg \\
\midrule
\SetCell[c=8]{l} \textbf{CC} & & & & & & & \\
\cmidrule[lr]{1-1}
DINOv2
& \valn{69.6} & \valn{64.7} & \valn{58.8} & \valn{55.7} & \valn{55.4} & \valn{57.6}
& \valn{60.3} \\
 + RASA
& \val{69.2}{-0.4} & \val{64.8}{0.1} & \val{60.2}{1.4} & \val{60.4}{4.7} & \val{59.5}{4.1} & \val{60.6}{3.0}
& \val{62.5}{2.2} \\
 + SOAP
& \val{68.8}{-0.8} & \val{64.7}{0.0} & \val{60.1}{1.3} & \val{\underline{60.8}}{5.1} & \val{\underline{59.9}}{4.5} & \val{\underline{61.3}}{3.7}
& \val{\underline{62.6}}{2.3} \\
Franca
& \val{\underline{71.6}}{2.0} & \val{\underline{66.3}}{1.6} & \val{\underline{61.8}}{3.0} & \val{58.4}{2.7} & \val{57.6}{2.2} & \val{58.3}{0.7}
& \val{62.3}{2.0} \\
CRISP
& \val{\textbf{74.3}}{4.7} & \val{\textbf{70.1}}{5.4} & \val{\textbf{64.3}}{5.5} & \val{\textbf{63.9}}{8.2} & \val{\textbf{63.3}}{7.9} & \val{\textbf{65.4}}{7.8}
& \val{\textbf{66.9}}{6.6} \\
\SetCell[c=8]{l} \textbf{SOC} & & & & & & & \\
\cmidrule[lr]{1-1}
DINOv2
& \valn{61.4} & \valn{47.2} & \valn{36.5} & \valn{28.8} & \valn{30.3} & \valn{32.1}
& \valn{39.4} \\
 + RASA
& \val{58.9}{-2.5} & \val{44.4}{-2.8} & \val{34.9}{-1.6} & \val{\underline{32.1}}{3.3} & \val{35.1}{4.8} & \val{38.2}{6.1}
& \val{40.6}{1.2} \\
 + SOAP
& \val{58.0}{-3.4} & \val{44.1}{-3.1} & \val{34.9}{-1.6} & \val{32.0}{3.2} & \val{\underline{35.7}}{5.4} & \val{\underline{39.2}}{7.1}
& \val{40.7}{1.3} \\
Franca
& \val{\underline{62.4}}{1.0} & \val{\underline{48.4}}{1.2} & \val{\underline{38.6}}{2.1} & \val{\underline{32.1}}{3.3} & \val{31.9}{1.6} & \val{33.3}{1.2}
& \val{\underline{41.1}}{1.7} \\
CRISP
& \val{\textbf{64.1}}{2.7} & \val{\textbf{49.3}}{2.1} & \val{\textbf{38.9}}{2.4} & \val{\textbf{35.1}}{6.3} & \val{\textbf{37.9}}{7.6} & \val{\textbf{41.7}}{9.6}
& \val{\textbf{44.5}}{5.1} \\
\SetCell[c=8]{l} \textbf{Cross-SOC} & & & & & & & \\
\cmidrule[lr]{1-1}
DINOv2
& \valn{52.1} & \valn{41.6} & \valn{34.7} & \valn{26.3} & \valn{25.4} & \valn{30.9}
& \valn{35.2} \\
 + RASA
& \val{49.2}{-2.9} & \val{39.1}{-2.5} & \val{32.6}{-2.1} & \val{29.4}{3.1} & \val{29.2}{3.8} & \val{33.0}{2.1}
& \val{35.4}{0.2} \\
 + SOAP
& \val{48.3}{-3.8} & \val{38.7}{-2.9} & \val{32.8}{-1.9} & \val{28.8}{2.5} & \val{29.4}{4.0} & \val{34.3}{3.4}
& \val{35.4}{0.2} \\
Franca
& \val{\underline{53.9}}{1.8} & \val{\textbf{43.7}}{2.1} & \val{\underline{34.8}}{0.1} & \val{\textbf{31.2}}{4.9} & \val{\underline{29.8}}{4.4} & \val{\underline{35.9}}{5.0}
& \val{\underline{38.2}}{3.0} \\
CRISP
& \val{\textbf{54.5}}{2.4} & \val{\underline{43.4}}{1.8} & \val{\textbf{35.8}}{1.1} & \val{\underline{30.9}}{4.6} & \val{\textbf{33.0}}{7.6} & \val{\textbf{36.0}}{5.1}
& \val{\textbf{38.9}}{3.7} \\
\bottomrule
\end{tblr}
}
\end{table}

\begin{findingbox}[]
\textbf{Finding 4:} CRISP improves both concept-level and instance-specific correspondence, while the relative performance gap between them remains similar to DINOv2.
Reducing absolute positional dependence improves matching without resolving object-relative spatial discrimination.
\end{findingbox}

\section{Conclusion}
We investigated how representation learning changes when absolute position is no longer rewarded as a shortcut for masked patch prediction.
Using CRISP as a pretraining intervention, we showed that position plays a more active role in DINOv2 than its presence in the final patch representations alone would suggest.
It shapes the prototype assignments used for patch-level supervision and may help stabilize the optimization of DINOv2's patch-level objective.

In visual correspondence, post-hoc positional suppression reveals a tradeoff between performance under small and large viewpoint changes.
We further found that post-hoc suppression of positional information does not fully eliminate the sensitivity to absolute position acquired during pretraining.
In contrast, reducing the positional incentive during pretraining improves correspondence across multiple benchmarks without exhibiting the same systematic tradeoff.
CRISP also demonstrates greater robustness to spatial displacement in a controlled translation experiment.

However, these improvements do not fully resolve the challenge of object-relative spatial discrimination.
While CRISP improves both concept-level and object-relative keypoint correspondence, the relative performance drop between the two is similar to that of DINOv2, suggesting that distinguishing semantically similar parts by their object-relative positions remains challenging.

We hope these findings motivate the design of future SSL frameworks that avoid rewarding absolute position as a shortcut during pretraining while encouraging the learning of object-relative spatial relationships.

\section*{Acknowledgments}
This work was funded, in part, by RCN (the Research Council of Norway)
through Visual Intelligence, Centre for Research-based Innovation
(grant no.~309439), and FRIPRO (grant nos.~315029, 360068, 364649, and 359216).
The computations were performed, in part, on resources provided by
Sigma2---the National Infrastructure for High-Performance Computing
and Data Storage in Norway (Project~NN8104K).

\section*{LLM Usage Statement}
ChatGPT (OpenAI) and Claude (Anthropic) were used extensively to assist with research, experimental implementation, and manuscript preparation.
Their use included literature discovery, preparing related work, refining experimental ideas, code generation and editing, and carrying out multistep experimental tasks.
These tools were also used for generating initial text drafts, editing and polishing the manuscript, providing reviewer-style feedback, generating figures, and formatting tables and experimental results.
All AI-generated content, suggestions, and experimental outputs were manually reviewed and validated by the authors, who take full responsibility for the submitted work.

{
    \small
    \bibliographystyle{IEEEtranN}
    \bibliography{abrv,cv-ml-master}
}

\appendix
\renewcommand\thetable{\Alph{section}.\arabic{table}}
\renewcommand\thefigure{\Alph{section}.\arabic{figure}}
\counterwithin{figure}{section}
\counterwithin{table}{section}
\counterwithin{equation}{section}

\newpage
\section{Extended Results}
\label{app:extended_results}
\paragraph{Instance-level performance.}
In Table~\ref{tab:cls_comparison}, we report classification and robustness performance following the DINOv2 evaluation protocol.
On the pretrained checkpoints, CRISP yields modest improvements on ImageNet (IN)~\citep{deng2009imagenet}, including $k$-NN and linear evaluation on IN-val and IN-Real~\citep{beyer2020are}, and performs on par with DINOv2 on IN-v2~\citep{recht2019do}.
To provide a fairer measure of generalization and robustness, we select the linear probe on IN-val and evaluate the same probe across all ImageNet variants, rather than selecting a separate probe for each subset.
Under distribution shift, CRISP improves on IN-A~\citep{hendrycks2021natural}, IN-R~\citep{hendrycks2021many}, and Sketch~\citep{wang2019learning}.
The strongest classification gains appear on the fine-grained iNaturalist-2018~\citep{vanhorn2018inaturalist} and iNaturalist-2021~\citep{vanhorn2021benchmarking} benchmarks, where distinguishing between visually similar categories requires especially discriminative semantic representations. Interestingly, HRFT degrades DINOv2 across nearly all classification and robustness benchmarks, with particularly large drops on the fine-grained iNaturalist datasets.
CRISP is substantially less sensitive to this procedure: HRFT improves several benchmarks, including $k$-NN, IN-val, IN-v2, and Sketch, while producing only modest decreases on the remaining benchmarks.
\begin{table}[tb]
\footnotesize
\setdiffwidths
\centering
\caption{Linear classification and robustness performance comparison across methods. Deltas are relative to DINOv2 with the same HRFT setting.}
\label{tab:cls_comparison}
\resizebox{\linewidth}{!}{%
\begin{tblr}{
  colspec={lcccccccccc},
  stretch=0,
  colsep=4pt,
  column{8}={rightsep=7pt},
  column{9}={leftsep=7pt},
  row{5,8}={bg=highlight},
}
\toprule
 & & \SetCell[c=6]{c} \textsc{Classification} & & & & & &
 \SetCell[c=3]{c} \textsc{Robustness} & & \\
\cmidrule[lr]{3-8}
\cmidrule[lr]{9-11}
\textsc{Method} & \textsc{HRFT}
& \textsc{iNat18} & \textsc{iNat21} & \textsc{$k$-NN}
& \textsc{IN-Real} & \textsc{IN-val} & \textsc{IN-v2}
& \textsc{IN-A} & \textsc{IN-R} & \textsc{sketch} \\
\midrule
DINOv2 & $\times$
& \valn{70.4} & \valn{78.7} & \valn{77.4}
& \valn{86.7} & \valn{80.9} & \valn{71.3}
& \valn{33.0} & \valn{\underline{44.6}} & \valn{30.6} \\
Franca & $\times$
& \val{\underline{72.2}}{1.8} & \val{\underline{79.9}}{1.2} & \val{\underline{78.0}}{0.6}
& \val{\underline{86.9}}{0.2} & \val{\textbf{81.6}}{0.7} & \val{71.3}{0.0}
& \val{\underline{39.0}}{6.0} & \val{44.3}{-0.3} & \val{\underline{32.5}}{1.9} \\
CRISP & $\times$
& \val{\textbf{72.7}}{2.3} & \val{\textbf{80.8}}{2.1} & \val{\textbf{79.0}}{1.6}
& \val{\textbf{87.1}}{0.4} & \val{\textbf{81.6}}{0.7} & \val{71.3}{0.0}
& \val{\textbf{39.5}}{6.5} & \val{\textbf{46.7}}{2.1} & \val{\textbf{33.3}}{2.7} \\
\midrule
DINOv2 & $\checkmark$
& \valn{63.5} & \valn{74.2} & \valn{74.4}
& \valn{86.1} & \valn{80.3} & \valn{69.4}
& \valn{28.3} & \valn{40.1} & \valn{30.6} \\
Franca & $\checkmark$
& \val{\underline{68.2}}{4.7} & \val{\underline{77.1}}{2.9} & \val{\underline{78.4}}{4.0}
& \val{\textbf{87.6}}{1.5} & \val{\textbf{82.3}}{2.0} & \val{\textbf{72.2}}{2.8}
& \val{\underline{39.0}}{10.7} & \val{\underline{42.0}}{1.9} & \val{\underline{32.2}}{1.6} \\
CRISP & $\checkmark$
& \val{\textbf{71.0}}{7.5} & \val{\textbf{79.1}}{4.9} & \val{\textbf{79.4}}{5.0}
& \val{\underline{87.3}}{1.2} & \val{\underline{82.2}}{1.9} & \val{\underline{71.9}}{2.5}
& \val{\textbf{40.7}}{12.4} & \val{\textbf{46.0}}{5.9} & \val{\textbf{33.4}}{2.8} \\
\bottomrule
\end{tblr}%
}
\end{table}

In Table~\ref{tab:retrieval_crisp}, we report instance retrieval and recognition results.
CRISP improves over DINOv2 on the Oxford and Paris landmark benchmarks~\citep{radenovic2018revisiting} under both protocols.
Objects in these datasets occupy approximately $40\%$ of the image on average~\citep{green2025find}, so positional cues can remain useful for retrieval.
In contrast, objects in INSTRE~\citep{wang2015instre} cover only $20$--$25\%$ of the image on average~\citep{green2025find}, and the dataset is curated with substantial variation in object scale and relative image position, together with cluttered and less contextual backgrounds, making absolute position a less reliable cue for retrieval.
Here, CRISP achieves its largest retrieval improvement over DINOv2.
We also evaluate DeepFashion2~\citep{ge2019deepfashion2}, where worn garments are annotated as seen from the \emph{front} or from the \emph{side/back}, and retrieve them between images with the same or a different viewpoint.
CRISP improves both settings, with a larger gain for cross-view retrieval.
Finally, on the Met artwork recognition benchmark~\citep{ypsilantis2021met}, CRISP improves all three metrics, with the largest gain in GAP, which additionally includes out-of-distribution distractor queries and rewards assigning them low confidence.
Franca performs below DINOv2 on all retrieval and recognition benchmarks.
\begin{table}[tb]
\footnotesize
\setdiffwidths
\centering
\caption{Instance-level retrieval and recognition performance. Deltas are relative to DINOv2.}
\label{tab:retrieval_crisp}
\resizebox{\linewidth}{!}{%
\begin{tblr}{
  colspec={lcccccccccc},
  stretch=0,
  colsep=4pt,
  column{3}={rightsep=7pt},
  column{4}={leftsep=7pt},
  column{5}={rightsep=7pt},
  column{6}={leftsep=7pt, rightsep=7pt},
  column{7}={leftsep=7pt},
  column{8}={rightsep=7pt},
  column{9}={leftsep=7pt},
  row{5}={bg=highlight},
}
\toprule
& \SetCell[c=2]{c} \textsc{Oxford} &
& \SetCell[c=2]{c} \textsc{Paris} &
& \textsc{INSTRE}
& \SetCell[c=2]{c} \textsc{DeepFashion2} &
& \SetCell[c=3]{c} \textsc{Met} & & \\
\cmidrule[lr]{2-3}
\cmidrule[lr]{4-5}
\cmidrule[lr]{6-6}
\cmidrule[lr]{7-8}
\cmidrule[lr]{9-11}
\textsc{Method}
& M & H & M & H & mAP & Same-View & Cross-View & GAP & GAP$^{-}$ & Acc \\
\midrule
DINOv2
& \valn{\underline{40.5}} & \valn{\underline{14.9}} & \valn{\underline{72.7}} & \valn{\underline{51.6}}
& \valn{\underline{46.8}}
& \valn{\underline{35.0}} & \valn{\underline{19.5}}
& \valn{\underline{20.6}} & \valn{\underline{46.4}} & \valn{\underline{51.0}} \\
Franca
& \val{39.2}{-1.3} & \val{11.8}{-3.1} & \val{70.5}{-2.2} & \val{47.6}{-4.0}
& \val{44.8}{-2.0}
& \val{31.8}{-3.2} & \val{18.9}{-0.6}
& \val{17.1}{-3.5} & \val{45.2}{-1.2} & \val{50.2}{-0.8} \\
CRISP
& \val{\textbf{44.7}}{4.2} & \val{\textbf{16.0}}{1.1} & \val{\textbf{75.3}}{2.6}
& \val{\textbf{54.7}}{3.1}
& \val{\textbf{56.2}}{9.4}
& \val{\textbf{38.2}}{3.2} & \val{\textbf{23.7}}{4.2}
& \val{\textbf{33.1}}{12.5} & \val{\textbf{53.8}}{7.4} & \val{\textbf{57.2}}{6.2} \\
\bottomrule
\end{tblr}%
}

\vspace{2pt}
{\scriptsize Oxford/Paris at 224px; INSTRE/DeepFashion2 at 518px. M/H denote the Medium and Hard protocols. DeepFashion2 reports top-20 accuracy.\par}
\end{table}

\paragraph{Dense and patch-level performance.}
In Table~\ref{tab:seg_depth_comparison}, we report linear segmentation, in-context segmentation and monocular depth estimation for the high-resolution fine-tuned models.
The post-hoc methods RASA and SOAP leave the linear segmentation and depth estimation performance of DINOv2 essentially unchanged and slightly improve in-context segmentation.
Franca achieves the highest segmentation performance under both protocols, with the largest gain for in-context segmentation on Pascal VOC~\citep{everingham2012pascal}.
CRISP performs comparably to DINOv2 on segmentation, slightly lower on Pascal VOC and slightly higher on ADE20K~\citep{zhou2017scene} under both protocols.
For depth estimation, CRISP and Franca improve over DINOv2 by the same margin on NYUv2~\citep{silberman2012indoor}, whereas on KITTI~\citep{geiger2013vision}, CRISP achieves the best results and Franca increases the RMSE relative to DINOv2.
\begin{table}[tb]
\footnotesize
\setdiffwidths
\centering
\caption{Linear segmentation, in-context segmentation, and monocular depth estimation performance comparison across methods. Lower RMSE and higher $\delta_1$ indicate better depth performance. Deltas are relative to DINOv2.}
\label{tab:seg_depth_comparison}
\resizebox{\linewidth}{!}{%
\begin{tblr}{
  colspec={lcccccccc},
  stretch=0,
  colsep=4pt,
  row{8}={bg=highlight},
}
\toprule
& \SetCell[c=2]{c} Lin. Seg. & & \SetCell[c=2]{c} In-Context & & \SetCell[c=4]{c} Depth & & & \\
\cmidrule[lr]{2-3}
\cmidrule[lr]{4-5}
\cmidrule[lr]{6-9}
& & & & & \SetCell[c=2]{c} NYUv2 & & \SetCell[c=2]{c} KITTI & \\
\cmidrule[lr]{6-7}
\cmidrule[lr]{8-9}
Method & VOC & ADE20K & VOC & ADE20K & RMSE $\downarrow$ & $\delta_1$ $\uparrow$ & RMSE $\downarrow$ & $\delta_1$ $\uparrow$ \\
\midrule
DINOv2
& \valn{\underline{81.6}} & \valn{42.6}
& \valn{72.1} & \valn{32.9}
& \valn{\underline{0.53}} & \valn{\underline{0.78}} & \valn{3.62} & \valn{0.88} \\
 + RASA
& \val{\underline{81.6}}{0.0} & \val{42.6}{0.0}
& \val{72.8}{0.7} & \val{33.5}{0.6}
& \valr{\underline{0.53}}{0.00} & \val{\underline{0.78}}{0.00} & \valr{\underline{3.60}}{-0.02} & \val{0.88}{0.00} \\
 + SOAP
& \val{\underline{81.6}}{0.0} & \val{42.6}{0.0}
& \val{\underline{73.2}}{1.1} & \val{\underline{33.7}}{0.8}
& \valr{\underline{0.53}}{0.00} & \val{\underline{0.78}}{0.00} & \valr{3.61}{-0.01} & \val{\underline{0.89}}{0.01} \\
Franca
& \val{\textbf{82.3}}{0.7} & \val{\textbf{43.8}}{1.2}
& \val{\textbf{76.0}}{3.9} & \val{\textbf{34.3}}{1.4}
& \valr{\textbf{0.50}}{-0.03} & \val{\textbf{0.81}}{0.03} & \valr{3.69}{0.07} & \val{\underline{0.89}}{0.01} \\
CRISP
& \val{81.3}{-0.3} & \val{\underline{43.2}}{0.6}
& \val{71.8}{-0.3} & \val{33.2}{0.3}
& \valr{\textbf{0.50}}{-0.03} & \val{\textbf{0.81}}{0.03} & \valr{\textbf{3.36}}{-0.26} & \val{\textbf{0.91}}{0.03} \\
\bottomrule
\end{tblr}%
}
\end{table}

\section{Extended Related Work}
\label{app:related_work}
\paragraph{Self-Supervised Learning.}
Self-supervised learning seeks to learn transferable representations from unlabeled data. Early joint-embedding methods relied on contrastive objectives with negative samples~\citep{chen2020simple, he2020momentum}, a dependence later shown to be avoidable through teacher–student asymmetry alone~\citep{grill2020bootstrap}. These methods produce image-level representations well suited to instance-level tasks such as classification, but less effectively capture the patch-level semantics needed for dense prediction. This limitation motivated masked image modeling (MIM). Rather than predicting whole-image embeddings, MIM methods learn by predicting the content of masked patches, with targets ranging from raw pixels~\citep{he2022masked,xie2022simmim,yang2026pursuit} and hand-crafted features such as HOG~\citep{wei2022masked} to discrete visual tokens~\citep{bao2022beit}, continuous latent representations~\citep{baevski2022data2vec,assran2023self,wu2025simplifying}, and assignments to non-parametric, memory-based codebooks~\citep{silva2025self,gidaris2024moca} or learned prototypes~\citep{zhou2022ibot,darcet2025cluster,govindarajan2023dino}. iBOT~\citep{zhou2022ibot} bridges instance and dense learning by pairing the global self-distillation objective of DINO~\citep{caron2021emerging} with a complementary patch-level loss in which masked tokens are supervised through prototype assignments from an online tokenizer. Several prominent follow-ups have focused on scaling the iBOT framework: DINOv2~\citep{oquab2024dinov2} through large-scale data curation and stabilized training recipes, DINOv3~\citep{simeoni2025dinov3} through further scaling coupled with Gram anchoring to preserve dense feature quality, Franca~\citep{venkataramanan2026franca} through hierarchical Matryoshka clustering, and LingBot~\citep{fu2026vision} through pretraining targeted at dense spatial perception. Rather than scaling the iBOT framework, we address a structural limitation that persists across all of these systems: the entanglement of positional information within patch representations. MIM objectives systematically encourage models to encode spatial location into patch tokens at the expense of semantic content~\citep{hjelkremtan2026suppressing}, a shortcut that scaling alone does not resolve. In this work, we propose to address this positional entanglement limitation  directly during \textit{pre-training}.

\paragraph{Other Forms of Feature Degradation.}
Beyond positional entanglement, feature degradation can also arise from high-norm patch outliers, where redundant patch tokens are repurposed to store global information, degrading local features~\citep{darcet2024vision, marouani2026revisiting}. To mitigate this, \citet{darcet2024vision} introduce register tokens, which participate in self-attention but are excluded from the final objective. \citet{marouani2026revisiting} further attribute degradation to tension between [CLS] and patch-token objectives, and mitigate it with separate normalization layers and early QKV projections. \citet{simeoni2025dinov3} identify a distinct form of degradation beyond high-norm outliers: with prolonged training, patch features lose locality, which harms dense prediction; they mitigate this with Gram anchoring. Our work differs in both target and mechanism. Rather than addressing high-norm outliers or loss of locality, we directly target \textit{positional entanglement} during pre-training, which persists even when those issues are mitigated~\citep{hjelkremtan2026suppressing}. Unlike the registers of \citet{darcet2024vision}, our coordinate registers are explicitly trained to capture positional information, whose contribution is removed from the teacher's patch tokens to produce more semantic patch-level targets.

\section{Analyzing Effects of Coordinate Registers}
\label{app:coord_analysis}
We investigate what the coordinate registers learn to encode and how their introduction affects the learned patch representations.
We first measure how much positional information the subspace of the coordinate registers captures and discuss the positional structure that remains in the patch representations, and then examine the image-level information carried by the coordinate registers.

\subsection{Positional Subspace and Residual Positional Structure}
\label{app:coord_subspace}
CRISP removes position from the teacher targets only to the extent that the coordinate registers capture it: each target is the teacher patch representation with its component in the two-dimensional subspace $\bar{Q}$ removed (Equation~\eqref{eq:semantic-token}).
We therefore ask how much of the positional information in the patch representations this subspace captures.
To answer this, we predict the location of each patch on the $16\times16$ patch grid of the 1{,}449 validation images of Pascal VOC 2012~\citep{everingham2012pascal} at $224\times224$ pixels, using the pretrained CRISP model.
We use the teacher, since its subspace $\bar{Q}$ is the one removed from the targets, and compare two inputs: the full 768-dimensional patch representations $z_i^{(t)}$, and their two \emph{positional coefficients} $\bar{a}_i=\bar{Q}^\top z_i^{(t)}$, the coordinates of each patch representation within the learned subspace.
For both inputs, we train a linear probe on VOC training images to predict the row and column of each patch.
For the positional coefficients, we additionally evaluate the coordinate predictor learned during pretraining, $\bar{g}_{\mathrm{coord}}$, the teacher's EMA of $g_{\mathrm{coord}}$, applied as during pretraining.
We report the mean absolute error (MAE) in patches and the coefficient of determination ($R^2$), separately for the row and the column.

Table~\ref{tab:coord_pred} shows that the two positional coefficients predict patch location more accurately than the full patch representations, although the probe on the full representations has access to all 768 dimensions.
Although the patch representations contain positional information, the coordinate objective trains the registers to identify the positional subspace of each image.
Because this subspace is computed separately for each image, the projection onto it can adapt to the image, whereas a linear probe on the full representations applies the same projection to every image.
The coordinate predictor learned during pretraining further reduces the error to below one patch on average.
The two-dimensional subspace that CRISP removes from the teacher targets therefore captures patch position at least as well as the full patch representations.

\begin{figure*}[tb]
    \centering
    \includegraphics[width=\linewidth]{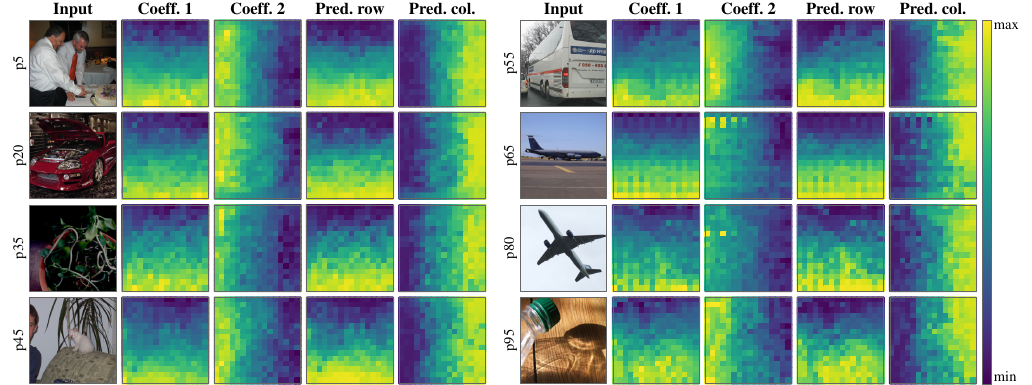}
    \caption{\textbf{Positional coefficients and predicted coordinates.} Each heatmap shows one value per patch of a VOC~\citep{everingham2012pascal} validation image ($16\times16$ patches). For each input, we show the two positional coefficients of each patch, each scaled to its own range, and the row and column that the coordinate predictor computes from them, from $0$ (top or left) to $1$ (bottom or right). Images are shown at the given percentile of the per-image prediction error, from low (p5) to high (p95).}
    \label{fig:coord_maps}
\end{figure*}

\paragraph{Structure of the Positional Coefficients.}
Figure~\ref{fig:coord_maps} illustrates what the two positional coefficients encode.
Each heatmap shows one value per patch, arranged on the $16\times16$ patch grid of the input image.
The second and third columns show the first and second positional coefficient of each patch.
If the subspace captures position independently of image content, these maps should vary smoothly with patch location and look alike across images.
The last two columns show the row and column that the coordinate predictor computes from the two coefficients.
A perfect prediction is a vertical gradient for the row, from $0$ at the top to $1$ at the bottom, and a horizontal gradient for the column, from $0$ on the left to $1$ on the right.
To show typical rather than selected examples, we rank the validation images by their mean prediction error and show the images at eight percentiles, from the 5th, with a low error, to the 95th, with a high error.

In all examples, the first coefficient changes gradually from the top to the bottom of the image and the second from left to right, despite the different image content.
This holds for all 1{,}449 validation images: the first coefficient correlates most strongly with the row of the patch and the second with its column, with median absolute correlations of $0.97$ and $0.95$.
The two coordinate registers therefore separate position into a vertical and a horizontal component, consistent with the vertical and horizontal structure of the dominant positional directions reported by \citet{hjelkremtan2026suppressing}.
The predicted coordinates reproduce the layout of the patch grid in all examples.
Even for the images with larger errors, the overall layout of the grid is preserved, and the largest deviations occur at isolated patches, for example in the uniform sky of the two airplane images.

\begin{table}[tb]
\footnotesize
\centering
\caption{\textbf{Coordinate prediction.} Error in predicting the row and column of each patch of the VOC validation images ($16\times16$ patches) from the full teacher patch representations or from their two positional coefficients, using a linear probe trained on VOC or the coordinate predictor learned during pretraining. MAE is measured in patches.}
\label{tab:coord_pred}
\resizebox{\linewidth}{!}{%
\begin{tblr}{
  colspec={llcccccc},
  stretch=0,
  colsep=4pt,
  rowsep=1pt,
  column{6}={rightsep=8pt},
  column{7}={leftsep=8pt},
}
\toprule
& & & \SetCell[c=3]{c} \textsc{MAE (patches)} $\downarrow$ & & & \SetCell[c=2]{c} $R^2$ $\uparrow$ & \\
\cmidrule[lr]{4-6}
\cmidrule[lr]{7-8}
\textsc{Features} & \textsc{Predictor} & \textsc{Dim.} & \textsc{Row} & \textsc{Col.} & \textsc{Mean} & \textsc{Row} & \textsc{Col.} \\
\midrule
Patch repr.   & Linear                     & 768 & 1.27 & 1.47 & 1.37 & 0.87 & 0.83 \\
Pos.\ coeff.  & Linear                     & 2   & 1.18 & 1.35 & 1.26 & 0.89 & 0.86 \\
Pos.\ coeff.  & $\bar{g}_{\mathrm{coord}}$ & 2   & \textbf{0.81} & \textbf{1.05} & \textbf{0.93} & \textbf{0.95} & \textbf{0.92} \\
\bottomrule
\end{tblr}%
}
\end{table}

\paragraph{Residual Positional Structure.}
Although the learned subspace captures position well, CRISP's patch representations are not free of positional information.
A linear probe still predicts patch location from the full representations with an average error of about $1.4$ patches (Table~\ref{tab:coord_pred}), and the Semantic Invariance analysis in Section~\ref{sec:prototype_organization} still finds spatially structured components, although with lower SI scores than for DINOv2 (Figure~\ref{fig:soap_4_maps}).
This follows from the design of CRISP, which does not penalize the encoding of position.
Instead, CRISP removes the component captured by the learned subspace from the teacher targets, which reduces the incentive for the student to predict the teacher targets from position alone.
Two factors may explain the remaining positional structure.
First, positional information outside the two-dimensional subspace is not removed from the targets.
Second, position may remain useful for masked patch prediction and for representing spatial relationships, and the model can retain it where it is beneficial.
Reducing the positional incentive therefore need not remove positional information entirely, consistent with the residual structure observed for CRISP.

\subsection{Image-Level Information in the Coordinate Registers}
\label{app:coord_info}
\begin{figure}[tb]
    \centering
    \includegraphics[width=\linewidth]{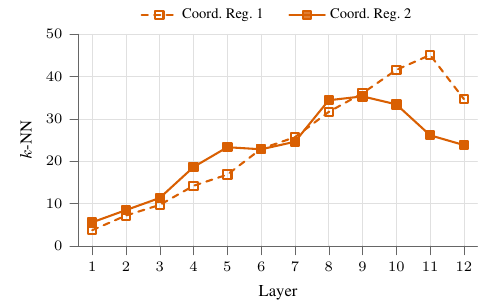}
    \caption{\textbf{Information in the coordinate registers.} ImageNet-1k $k$-NN top-1 accuracy of the representations of CRISP's two coordinate registers at each transformer layer.}
    \label{fig:2_reg_knn}
\end{figure}
We next investigate whether the coordinate registers learn to encode information beyond position.
Like the conventional registers introduced by \citet{darcet2024vision}, coordinate registers participate in self-attention throughout the transformer and can aggregate information from patch tokens.
Unlike conventional registers, however, their final-layer representations are explicitly supervised through the coordinate prediction objective.
Consequently, they may encode information beyond position in intermediate layers before specializing toward their positional objective.

To examine this, we evaluate ImageNet-1k k-NN classification using the representations of CRISP's two coordinate registers extracted from successive transformer layers.
Figure~\ref{fig:2_reg_knn} shows that both registers acquire increasingly class-discriminative information in intermediate layers, before their k-NN accuracy declines toward the final layer.
Since coordinate supervision is applied to the final representations, this decline is consistent with increasing specialization toward positional information.
Together, these observations suggest that coordinate registers may serve a dual role: supporting positional prediction at the final layer while retaining some image-level information in intermediate layers, similar to conventional registers, albeit to a lesser degree.

\section{Configuration-Matched Comparison}
\label{app:register_matched}
Our preceding analysis in Section~\ref{app:coord_analysis} suggests that coordinate registers retain some class-discriminative information, similar to the conventional registers introduced by \citet{darcet2024vision}, but to a lesser extent, particularly in the final layers where they are supervised to predict position.
This raises the question of whether CRISP's improvements arise from reducing the positional incentive during pretraining or from the additional representational capacity provided by register tokens.
To investigate this, we compare DINOv2 with four conventional registers against CRISP with two coordinate registers and two conventional registers.
Both models are trained for the full 625k iterations with $8{,}192$ prototypes, matching training duration, register count, and prototype vocabulary size.
The two models therefore differ only in the mechanism introduced in Sections~\ref{sec:learning_pos} and~\ref{sec:remove_pos}.

This complementary experiment examines whether the benefits observed in our main evaluations persist under these matched configurations.
\begin{figure}[tb]
    \centering
    \includegraphics[width=\linewidth]{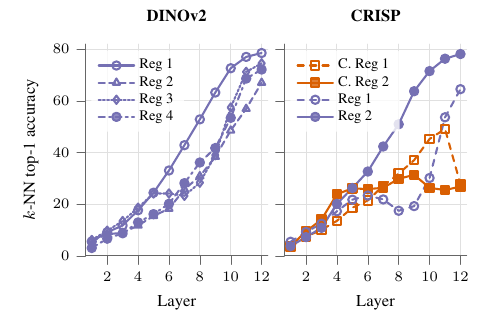}
    \caption{\textbf{Information in the registers under matched configurations.} ImageNet-1k $k$-NN top-1 accuracy of the representations of each register at each transformer layer, for DINOv2 with four conventional registers and CRISP with two coordinate and two conventional registers.}
    \label{fig:register_knn}
\end{figure}

Figure~\ref{fig:register_knn} compares the class-discriminative information encoded by the registers across transformer layers, measured using ImageNet-1k k-NN classification.
In DINOv2, all four conventional registers exhibit increasing classification accuracy toward the final layers.
A similar trend is observed for CRISP's two conventional registers, whereas its coordinate registers exhibit substantially lower accuracy and do not show the same sustained improvement in the later layers.
This distinction is consistent with their different objectives: conventional registers remain available for aggregating image-level information, while coordinate registers are additionally supervised to predict patch positions.
The results suggest that coordinate registers retain some class-discriminative information but serve a different role from conventional registers, particularly toward the output of the transformer.

\begin{figure}[tb]
    \centering
    \includegraphics[width=\linewidth]{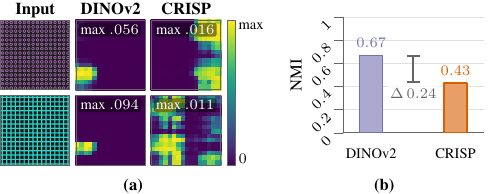}%
    {\phantomsubcaption\label{fig:matched_heatmaps}}%
    {\phantomsubcaption\label{fig:matched_nmi}}
    \caption{\textbf{Positional dependence of prototype assignments under matched configurations.} \textbf{(a)} Spatial distribution of the prototype with the highest total assignment probability for two inputs with identical content at every patch location, normalized to sum to one. \textbf{(b)} NMI between the assigned prototype and patch position. Both models use 8{,}192 prototypes and four registers.}
    \label{fig:matched_posdep}
\end{figure}

\paragraph{Positional Dependence.}
In the main comparison, DINOv2 and CRISP use prototype vocabularies of different sizes, which may affect the measured dependence of prototype assignments on position.
We therefore repeat the prototype-position NMI of Figure~\ref{fig:nmi} and the Semantic Invariance analysis of Figure~\ref{fig:soap_4_maps} on the pretrained register-matched models, following the protocols in Appendices~\ref{app:position_heatmap} and~\ref{app:si_score}.
With the smaller vocabulary of 8{,}192 prototypes, the positional dependence of DINOv2's prototype assignments decreases: its NMI drops from $0.88$ to $0.67$ (Figure~\ref{fig:matched_nmi}), and the maxima of its prototype heatmaps are generally lower than for the original configuration in Figure~\ref{fig:pos_fig_app} (Figure~\ref{fig:matched_heatmaps}).
This suggests that a smaller vocabulary constrains the prototypes, so that positional information is encoded into fewer prototypes that each cover a larger region of the image.
CRISP further reduces the NMI to $0.43$, and its top prototypes are spread over a large part of the grid.

\begin{figure}[tb]
    \centering
    \includegraphics[width=\linewidth]{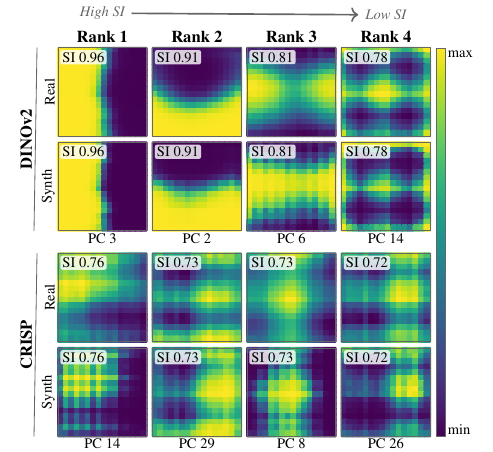}
    \caption{\textbf{Semantic Invariance under matched configurations.} Response maps of the four principal components with the highest SI scores on ImageNet-1k (Real) and synthetic (Synth) inputs for the register-matched DINOv2 and CRISP, as in Figure~\ref{fig:soap_4_maps}.}
    \label{fig:matched_si}
\end{figure}

However, restricting the positional entanglement to fewer prototypes does not remove the pronounced positional artifacts in DINOv2.
The leading principal components of DINOv2 still receive high SI scores and exhibit pronounced positional patterns that persist on synthetic inputs, whereas the highest-scoring components of CRISP receive lower SI scores (Figure~\ref{fig:matched_si}).
Reducing the positional incentive therefore reduces positional dependence in both the prototype assignments and the patch representations, also under matched training duration, register count and prototype vocabulary.

\paragraph{Downstream Performance.}
We next compare the two models across a broader range of downstream tasks under these matched configurations.
Table~\ref{tab:cls_comparison_app} reports classification and robustness performance. CRISP closely matches DINOv2 on ImageNet-1k and iNaturalist-2018, with small differences across the evaluated robustness benchmarks.
Similarly, the instance retrieval results in Table~\ref{tab:retrieval_registers} show improvements on Oxford, INSTRE, and both DeepFashion2 settings, with slightly lower performance on Paris. Together, these results indicate that CRISP maintains broadly competitive instance-level representations despite dedicating two registers to positional supervision.
\begin{table}[tb]
\footnotesize
\setdiffwidths
\centering
\caption{Linear classification and robustness performance comparison across methods. Deltas are relative to DINOv2.}
\label{tab:cls_comparison_app}
\resizebox{\linewidth}{!}{%
\begin{tblr}{
  colspec={lcccccccccc},
  stretch=0,
  colsep=4pt,
  column{8}={rightsep=7pt},
  column{9}={leftsep=7pt},
  row{4}={bg=highlight},
}
\toprule
 & & &
 \SetCell[c=5]{c} \textsc{Classification} & & & & &
 \SetCell[c=3]{c} \textsc{Robustness} & & \\
\cmidrule[lr]{4-8}
\cmidrule[lr]{9-11}
\textsc{Method}
& \textsc{C. Reg.} & \textsc{Reg.}
& \textsc{iNat18} & \textsc{$k$-NN}
& \textsc{IN-Real} & \textsc{IN-val} & \textsc{IN-v2}
& \textsc{IN-A} & \textsc{IN-R} & \textsc{sketch} \\
\midrule
DINOv2 & 0 & 4
& \valn{72.5} & \valn{79.0}
& \valn{87.0} & \valn{81.5} & \valn{\textbf{71.4}}
& \valn{\textbf{39.7}} & \valn{46.1} & \valn{32.6} \\
CRISP & 2 & 2
& \val{\textbf{72.6}}{0.1} & \val{79.0}{0.0}
& \val{87.0}{0.0} & \val{\textbf{81.6}}{0.1} & \val{71.3}{-0.1}
& \val{39.3}{-0.4} & \val{\textbf{47.0}}{0.9} & \val{\textbf{33.3}}{0.7} \\
\bottomrule
\end{tblr}%
}
\end{table}

\begin{table}[tb]
\footnotesize
\setdiffwidths
\centering
\caption{Instance-level retrieval performance. Deltas are relative to DINOv2.}
\label{tab:retrieval_registers}
\resizebox{\linewidth}{!}{%
\begin{tblr}{
  colspec={lccccccccc},
  stretch=0,
  colsep=4pt,
  column{5}={rightsep=7pt},
  column{6}={leftsep=7pt},
  column{7}={rightsep=7pt},
  column{8}={leftsep=7pt, rightsep=7pt},
  column{9}={leftsep=7pt},
  row{4}={bg=highlight},
}
\toprule
& & & \SetCell[c=2]{c} \textsc{Oxford} &
& \SetCell[c=2]{c} \textsc{Paris} &
& \textsc{INSTRE}
& \SetCell[c=2]{c} \textsc{DeepFashion2} & \\
\cmidrule[lr]{4-5}
\cmidrule[lr]{6-7}
\cmidrule[lr]{8-8}
\cmidrule[lr]{9-10}
\textsc{Method}
& \textsc{C. Reg.} & \textsc{Reg.}
& M & H & M & H & mAP & Same-View & Cross-View \\
\midrule
DINOv2 & 0 & 4
& \valn{42.8} & \valn{13.4} & \valn{\textbf{75.6}} & \valn{\textbf{54.9}}
& \valn{56.5}
& \valn{36.7} & \valn{21.7} \\
CRISP & 2 & 2
& \val{\textbf{44.9}}{2.1} & \val{\textbf{16.9}}{3.5} & \val{74.8}{-0.8} & \val{53.9}{-1.0}
& \val{\textbf{57.2}}{0.7}
& \val{\textbf{39.9}}{3.2} & \val{\textbf{24.1}}{2.4} \\
\bottomrule
\end{tblr}%
}

\vspace{2pt}
\end{table}
We next evaluate dense prediction in Table~\ref{tab:seg_depth_registers}.
Under the matched register configuration, CRISP achieves clear improvements in zero-shot in-context segmentation, while remaining competitive with DINOv2 in linear segmentation and depth estimation, where the gains are more modest.
Together with the in-context segmentation results in Table~\ref{tab:scaling_table}, this suggests that reducing positional artifacts is particularly beneficial when downstream tasks rely directly on raw patch representations.
One possible explanation is that supervised linear probes can learn to suppress position-related directions when they are detrimental to performance, partially mitigating the effects of positional entanglement.
\begin{table}[tb]
\footnotesize
\setdiffwidths
\centering
\caption{Linear segmentation, in-context segmentation, and monocular depth estimation performance. In-context segmentation reports Hummingbird mIoU. Lower RMSE and higher $\delta_1$ indicate better depth performance. Deltas are relative to DINOv2.}
\label{tab:seg_depth_registers}
\resizebox{\linewidth}{!}{%
\begin{tblr}{
  colspec={lcccccccccc},
  stretch=0,
  colsep=4pt,
  row{5}={bg=highlight},
}
\toprule
& & & \SetCell[c=2]{c} Linear Segmentation & & \SetCell[c=2]{c} In-Context & & \SetCell[c=4]{c} Linear Depth & & & \\
\cmidrule[lr]{4-5}
\cmidrule[lr]{6-7}
\cmidrule[lr]{8-11}
& & & & & & & \SetCell[c=2]{c} NYUv2 & & \SetCell[c=2]{c} KITTI & \\
\cmidrule[lr]{8-9}
\cmidrule[lr]{10-11}
Method & C. Reg. & Reg. & VOC & ADE20K & VOC & ADE20K & RMSE $\downarrow$ & $\delta_1$ $\uparrow$ & RMSE $\downarrow$ & $\delta_1$ $\uparrow$ \\
\midrule
DINOv2 & 0 & 4
& \valn{81.8} & \valn{43.5}
& \valn{71.1} & \valn{33.6}
& \valn{0.50} & \valn{0.81} & \valn{3.48} & \valn{0.91} \\
CRISP & 2 & 2
& \val{\textbf{82.1}}{0.3} & \val{\textbf{43.8}}{0.3}
& \val{\textbf{73.5}}{2.4} & \val{\textbf{33.9}}{0.3}
& \valr{\textbf{0.49}}{-0.01} & \val{\textbf{0.82}}{0.01} & \valr{\textbf{3.43}}{-0.05} & \val{0.91}{0.00} \\
\bottomrule
\end{tblr}%
}
\end{table}

\begin{table}[tb]
\footnotesize
\setdiffwidthsat{\scriptsize}
\centering
\caption{\textbf{Correspondence.}
SPair-71k reports PCK@0.1 and NAVI recall@2cm; viewpoint variation increases
from left to right. NAVI bins are viewpoint angle ranges in degrees.
Deltas are relative to DINOv2.}
\label{tab:viewpoint_registers}
\resizebox{\linewidth}{!}{%
\begin{tblr}{
  colspec={l cc ccc cccc},
  cells={font=\scriptsize},
  row{1-2}={font=\scriptsize},
  colsep=2pt,
  stretch=0,
  column{6}={rightsep=7pt},
  column{7}={leftsep=7pt},
  row{4}={bg=highlight},
}
\toprule
 & & & \SetCell[c=3]{c} \textsc{Semantic (SPair-71k)} & &
 & \SetCell[c=4]{c} \textsc{Geometric (NAVI)} & & & \\
\cmidrule[lr]{4-6}
\cmidrule[lr]{7-10}
\textsc{Method}
& \textsc{C. Reg.} & \textsc{Reg.}
& \textsc{vp0}
& \textsc{vp1}
& \textsc{vp2}
& \textsc{0--30}
& \textsc{30--60}
& \textsc{60--90}
& \textsc{90--120} \\
\midrule
DINOv2 & 0 & 4
& \valn{44.5} & \valn{40.3} & \valn{39.3}
& \valn{\textbf{91.1}} & \valn{63.0} & \valn{39.3} & \valn{25.7} \\
CRISP & 2 & 2
& \val{\textbf{45.5}}{1.0} & \val{\textbf{43.1}}{2.8} & \val{\textbf{44.4}}{5.1}
& \val{90.5}{-0.6} & \val{64.2}{1.2} & \val{\textbf{41.2}}{1.9} & \val{\textbf{27.8}}{2.1} \\
\bottomrule
\end{tblr}
}
\vspace{2pt}
\end{table}

\begin{table}[tb]
\centering
\setdiffwidthsat{\footnotesize}
\caption{Correspondence on SOCO~\citep{dunkel2026soco} (PCK@0.10) stratified by relative viewpoint
difference, on CC, SOC and Cross-SOC. \emph{Avg} first computes PCK within each
viewpoint bin and then gives all six bins equal weight. Deltas are relative to DINOv2 within each benchmark.}
\label{tab:soco_viewpoint_registers}
\resizebox{\linewidth}{!}{%
\begin{tblr}{
  colspec={l cc cccccc c},
  cells={font=\footnotesize},
  colsep=4.5pt,
  rowsep=2pt,
  stretch=0,
  row{5,8,11}={bg=highlight},
  row{6,9}={abovesep=7pt},
  column{10}={leftsep=6pt},
}
\toprule
& & & \SetCell[c=6]{c} \textsc{Relative viewpoint difference} & & & & &
& \textsc{Overall} \\
\cmidrule[lr]{4-9}
\cmidrule[lr]{10}
\textsc{Model}
& \textsc{C. Reg.} & \textsc{Reg.}
& $0$--$30^\circ$ & $30$--$60^\circ$ & $60$--$90^\circ$
& $90$--$120^\circ$ & $120$--$150^\circ$ & $150$--$180^\circ$
& Avg \\
\midrule
\SetCell[c=10]{l} \textbf{CC} & & & & & & & & & \\
\cmidrule[lr]{1-1}
DINOv2 & 0 & 4
& \valn{74.2} & \valn{69.8} & \valn{65.2} & \valn{62.0} & \valn{61.8} & \valn{63.1}
& \valn{66.0} \\
CRISP & 2 & 2
& \val{\textbf{74.8}}{0.6} & \val{\textbf{71.4}}{1.6} & \val{\textbf{67.5}}{2.3} & \val{\textbf{66.8}}{4.8} & \val{\textbf{65.8}}{4.0} & \val{\textbf{67.1}}{4.0}
& \val{\textbf{68.9}}{2.9} \\
\SetCell[c=10]{l} \textbf{SOC} & & & & & & & & & \\
\cmidrule[lr]{1-1}
DINOv2 & 0 & 4
& \valn{\textbf{64.2}} & \valn{\textbf{50.4}} & \valn{\textbf{40.3}} & \valn{34.2} & \valn{35.6} & \valn{38.0}
& \valn{43.8} \\
CRISP & 2 & 2
& \val{64.0}{-0.2} & \val{49.8}{-0.6} & \val{39.8}{-0.5} & \val{\textbf{37.3}}{3.1} & \val{\textbf{39.3}}{3.7} & \val{\textbf{42.6}}{4.6}
& \val{\textbf{45.5}}{1.7} \\
\SetCell[c=10]{l} \textbf{Cross-SOC} & & & & & & & & & \\
\cmidrule[lr]{1-1}
DINOv2 & 0 & 4
& \valn{\textbf{55.1}} & \valn{45.0} & \valn{38.3} & \valn{31.7} & \valn{31.0} & \valn{35.3}
& \valn{39.4} \\
CRISP & 2 & 2
& \val{\textbf{55.1}}{0.0} & \val{\textbf{45.2}}{0.2} & \val{\textbf{38.4}}{0.1} & \val{\textbf{33.7}}{2.0} & \val{\textbf{34.3}}{3.3} & \val{\textbf{36.4}}{1.1}
& \val{\textbf{40.5}}{1.1} \\
\bottomrule
\end{tblr}
}
\end{table}

The most pronounced differences emerge in visual correspondence (Table~\ref{tab:viewpoint_registers}).
On SPair-71k~\citep{min2019spair}, CRISP improves across all viewpoint categories, with gains increasing substantially as viewpoint differences grow.
A similar pattern emerges on NAVI~\citep{jampani2023navi}, where DINOv2 retains a slight advantage under small viewpoint changes, while CRISP increasingly outperforms it under larger viewpoint differences.
These results closely mirror the findings in Section~\ref{sec:consequences}, showing that CRISP's correspondence improvements persist under the matched training configuration.

Table~\ref{tab:soco_viewpoint_registers} extends this comparison to SOCO~\citep{dunkel2026soco}, where CRISP improves average performance across CC, SOC, and Cross-SOC.
On CC, improvements are observed throughout the evaluated viewpoint range, with particularly large gains under substantial viewpoint changes.
On SOC, DINOv2 retains a slight advantage under small viewpoint differences, whereas CRISP achieves increasingly larger improvements as viewpoint variation grows.
Cross-SOC exhibits a similar trend, with the largest gains occurring under substantial viewpoint changes.
These results reinforce our central observation that reducing the positional incentive during pretraining is particularly beneficial when spatial alignment decreases.
Notably, the improvements persist despite CRISP dedicating two of its four registers to positional supervision, rather than using all four as conventional registers.

Under matched configurations, the correspondence gains of CRISP remain positive but are generally smaller than in the main comparison, most notably on SOCO and under large viewpoint changes on NAVI, whereas the gain on SPair-71k under the largest viewpoint differences is similar.
Overall, the register-matched comparison confirms the direction of our main findings, while indicating that the magnitude of the correspondence improvements depends on the training configuration.

\section{Implementation Details}
\label{app:implementation_details}

\subsection{Pretraining}
\label{app:impl_pretraining}
We implement CRISP in the DINOv2 codebase~\citep{oquab2024dinov2} as extended by Franca~\citep{venkataramanan2026franca} and pretrain on ImageNet-21k.
Table~\ref{tab:crisp_vitb_recipes} lists the pretraining hyperparameters.
The DINOv2 models that we train ourselves use the same settings without the CRISP-specific components, with the number of prototypes and registers listed in Table~\ref{tab:checkpoints}.

\noindent\textbf{Coordinate registers.}
The two coordinate registers are learnable tokens placed directly after the [CLS] token, like the registers of \citet{darcet2024vision}.
We initialize them from a truncated normal distribution with standard deviation $0.02$, as for the positional embeddings, instead of DINOv2's near-zero register initialization (standard deviation $10^{-6}$), so that the Gram--Schmidt basis in Equation~\eqref{eq:gram-schmidt} is well conditioned from the start of training.
In the register-matched configuration (Appendix~\ref{app:register_matched}), the two conventional registers keep DINOv2's initialization.

\noindent\textbf{Training schedules.}
We use schedules of 125k and 625k iterations, corresponding to 100 and 500 epochs of 1,250 iterations at a global batch size of 2,048.
The two schedules are separate training runs rather than intermediate checkpoints of a single run: the learning-rate warmup covers the first 16\% of each run (20k and 100k iterations), and the learning-rate, weight-decay and teacher-momentum schedules are defined over the full length of each run.
The 125k-iteration results in Table~\ref{tab:scaling_table} and Appendix~\ref{app:proto_ablations} therefore reflect a shorter training schedule, not an earlier stage of the 625k-iteration models.

\begin{table*}[tb]
\centering
\caption{CRISP pretraining recipes for the ViT-B experiments. Both runs use an
identical configuration apart from the schedule length.}
\label{tab:crisp_vitb_recipes}
\begin{subtable}[t]{0.48\textwidth}
    \centering
    \caption{ViT-B, 125k iterations}
    \label{tab:recipe_vitb_125k}
    \scriptsize
    \begin{tabular}{ll}
        \toprule
        \textbf{Hyperparameter} & \textbf{Value} \\
        \midrule
        \multicolumn{2}{l}{\textbf{Architecture}} \\
        Capacity              & \texttt{vit\_base} \\
        Patch size                & 14 \\
        FFN layer                 & SwiGLU \\
        Layerscale                & $1$e$-5$ \\
        Stochastic depth          & 0.1 \\
        \addlinespace
        \multicolumn{2}{l}{\textbf{Optimization}} \\
        Optimizer                 & AdamW \\
        AdamW $\beta$             & (0.9, 0.999) \\
        Batch size                & 2048 \\
        Learning rate             & $7.06$e$-4$ \\
        Warmup length             & 20k iterations \\
        Min.\ lr                  & $1$e$-6$ \\
        Weight decay              & $0.04 \rightarrow 0.2$ \\
        Gradient clipping         & 3.0 \\
        Patch embed lr            & $0.2 \cdot$ lr \\
        Freeze last layer         & 1250 iterations \\
        Teacher momentum          & $0.994 \rightarrow 1$ \\
        Iterations       & 125k \\
        Training dtype            & fp16 \\
        Parallelism               & FSDP \\
        \addlinespace
        \multicolumn{2}{l}{\textbf{Objective}} \\
        Number of prototypes      & 8192 \\
        Head bottleneck dim       & 384 (DINO), 256 (iBOT) \\
        Target balancing          & Sinkhorn--Knopp \\
        Num SK iter               & 3 \\
        Student temperature       & 0.1 \\
        Teacher temperature       & $0.04 \rightarrow 0.07$ \\
        KoLeo weight              & 0.1 \\
        \addlinespace
        \multicolumn{2}{l}{\textbf{CRISP}} \\
        Coordinate registers      & 2 \\
        $\mathcal{L}_{\text{coord}}$ weight & 1.0 \\
        Coordinate loss           & smooth L1 \\
        Smooth L1 $\beta$         & 1.0 \\
        Coord.\ predictor         & 2-layer MLP \\
        Coord.\ predictor hidden  & 128 \\
        Coord.\ predictor act.    & GELU \\
        \addlinespace
        \multicolumn{2}{l}{\textbf{Data}} \\
        Dataset                   & ImageNet-21k \\
        Global crops              & $2 \times 224$ \\
        Global crop scale         & $[0.32, 1.0]$ \\
        Local crops               & $8 \times 98$ \\
        Local crop scale          & $[0.05, 0.32]$ \\
        \bottomrule
    \end{tabular}
\end{subtable}
\hfill
\begin{subtable}[t]{0.48\textwidth}
    \centering
    \caption{ViT-B, 625k iterations}
    \label{tab:recipe_vitb_625k}
    \scriptsize
    \begin{tabular}{ll}
        \toprule
        \textbf{Hyperparameter} & \textbf{Value} \\
        \midrule
        \multicolumn{2}{l}{\textbf{Architecture}} \\
        Capacity                  & \texttt{vit\_base} \\
        Patch size                & 14 \\
        FFN layer                 & SwiGLU \\
        Layerscale                & $1$e$-5$ \\
        Stochastic depth          & 0.1 \\
        \addlinespace
        \multicolumn{2}{l}{\textbf{Optimization}} \\
        Optimizer                 & AdamW \\
        AdamW $\beta$             & (0.9, 0.999) \\
        Batch size                & 2048 \\
        Learning rate             & $7.06$e$-4$ \\
        Warmup length             & 100k iterations \\
        Min.\ lr                  & $1$e$-6$ \\
        Weight decay              & $0.04 \rightarrow 0.2$ \\
        Gradient clipping         & 3.0 \\
        Patch embed lr            & $0.2 \cdot$ lr \\
        Freeze last layer         & 1250 iterations \\
        Teacher momentum          & $0.994 \rightarrow 1$ \\
        Iterations                & 625k \\
        Training dtype            & fp16 \\
        Parallelism               & FSDP \\
        \addlinespace
        \multicolumn{2}{l}{\textbf{Objective}} \\
        Number of prototypes      & 8192 \\
        Head bottleneck dim       & 384 (DINO), 256 (iBOT) \\
        Target balancing          & Sinkhorn--Knopp \\
        Num SK iter               & 3 \\
        Student temperature       & 0.1 \\
        Teacher temperature       & $0.04 \rightarrow 0.07$ \\
        KoLeo weight              & 0.1 \\
        \addlinespace
        \multicolumn{2}{l}{\textbf{CRISP}} \\
        Coordinate registers      & 2 \\
        $\mathcal{L}_{\text{coord}}$ weight & 1.0 \\
        Coordinate loss           & smooth L1 \\
        Smooth L1 $\beta$         & 1.0 \\
        Coord.\ predictor         & 2-layer MLP \\
        Coord.\ predictor hidden  & 128 \\
        Coord.\ predictor act.    & GELU \\
        \addlinespace
        \multicolumn{2}{l}{\textbf{Data}} \\
        Dataset                   & ImageNet-21k \\
        Global crops              & $2 \times 224$ \\
        Global crop scale         & $[0.32, 1.0]$ \\
        Local crops               & $8 \times 98$ \\
        Local crop scale          & $[0.05, 0.32]$ \\
        \bottomrule
    \end{tabular}
\end{subtable}
\end{table*}

\subsection{High-Resolution Fine-Tuning}
\label{app:impl_hrft}
We fine-tune the 625k-iteration CRISP models at higher resolution following the protocol and official implementation of Franca~\citep{venkataramanan2026franca}, which also produced the released high-resolution DINOv2 and Franca checkpoints.
Fine-tuning proceeds in two phases: 30k iterations with global and local crops of $364^2$ and $112^2$ pixels, followed by 10k iterations at $518^2$ and $168^2$ pixels, both on Franca's fine-tuning mixture of 1,444,270 images from ImageNet-1k, COCO, ADE20K, Pascal VOC 2012 and KITTI.
The coordinate objective and the projection of the teacher targets remain active during high-resolution fine-tuning.
The register-matched DINOv2 model (Appendix~\ref{app:register_matched}) is fine-tuned with the same procedure.

\subsection{Model Checkpoints}
\label{app:impl_checkpoints}
Table~\ref{tab:checkpoints} lists all models evaluated in the paper and this appendix, together with the results in which each appears.

\begin{table*}[tb]
\centering
\caption{\textbf{Model checkpoints.} All models are ViT-B/14 pretrained on ImageNet-21k. \textsc{C.\ Reg.} and \textsc{Reg.} denote the number of coordinate and conventional registers. HRFT models are the corresponding pretrained models after high-resolution fine-tuning (Appendix~\ref{app:impl_hrft}). Franca uses nested Matryoshka prototype heads~\citep{venkataramanan2026franca}. RASA and SOAP are applied post hoc to the high-resolution fine-tuned DINOv2.}
\label{tab:checkpoints}
\scriptsize
\begin{tblr}{
  colspec={llrrccccll},
  stretch=0,
  colsep=3.5pt,
  rowsep=1pt,
}
\toprule
\textsc{ID} & \textsc{Model} & \textsc{Iter.} & \textsc{Prototypes} & \textsc{C.\ Reg.} & \textsc{Reg.} & \textsc{KoLeo} & \textsc{HRFT} & \textsc{Weights} & \textsc{Used in} \\
\midrule
D1    & DINOv2 & 625k & 131{,}072 & 0 & 0 & $\checkmark$ & $\times$     & Released & Figs.~\ref{fig:pos_heatmaps}, \ref{fig:nmi}, \ref{fig:soap_4_maps}, \ref{fig:pos_fig_app}; Tabs.~\ref{tab:scaling_table}, \ref{tab:cls_comparison}, \ref{tab:retrieval_crisp}, \ref{tab:ablation_koleo_prototypes} \\
D1-HR & DINOv2 & 625k & 131{,}072 & 0 & 0 & $\checkmark$ & $\checkmark$ & Released & Fig.~\ref{fig:translation_b}; Tabs.~\ref{tab:viewpoint_robustness}, \ref{tab:soco_viewpoint}, \ref{tab:cls_comparison}, \ref{tab:seg_depth_comparison} \\
F1    & Franca & 625k & -- & 0 & 0 & $\checkmark$ & $\times$     & Released & Tabs.~\ref{tab:cls_comparison}, \ref{tab:retrieval_crisp} \\
F1-HR & Franca & 625k & -- & 0 & 0 & $\checkmark$ & $\checkmark$ & Released & Tabs.~\ref{tab:viewpoint_robustness}, \ref{tab:soco_viewpoint}, \ref{tab:cls_comparison}, \ref{tab:seg_depth_comparison} \\
C1    & CRISP  & 625k & 8{,}192   & 2 & 0 & $\checkmark$ & $\times$     & Ours & Figs.~\ref{fig:pos_heatmaps}, \ref{fig:nmi}, \ref{fig:soap_4_maps}, \ref{fig:coord_maps}, \ref{fig:2_reg_knn}, \ref{fig:pos_fig_app}; Tabs.~\ref{tab:scaling_table}, \ref{tab:cls_comparison}, \ref{tab:retrieval_crisp}, \ref{tab:coord_pred}, \ref{tab:ablation_koleo_prototypes} \\
C1-HR & CRISP  & 625k & 8{,}192   & 2 & 0 & $\checkmark$ & $\checkmark$ & Ours & Fig.~\ref{fig:translation_b}; Tabs.~\ref{tab:viewpoint_robustness}, \ref{tab:soco_viewpoint}, \ref{tab:cls_comparison}, \ref{tab:seg_depth_comparison} \\
\midrule
D2    & DINOv2 & 625k & 8{,}192   & 0 & 4 & $\checkmark$ & $\times$     & Ours & Figs.~\ref{fig:register_knn}, \ref{fig:matched_posdep}, \ref{fig:matched_si}; Tabs.~\ref{tab:cls_comparison_app}, \ref{tab:retrieval_registers} \\
D2-HR & DINOv2 & 625k & 8{,}192   & 0 & 4 & $\checkmark$ & $\checkmark$ & Ours & Tabs.~\ref{tab:seg_depth_registers}, \ref{tab:viewpoint_registers}, \ref{tab:soco_viewpoint_registers} \\
C2    & CRISP  & 625k & 8{,}192   & 2 & 2 & $\checkmark$ & $\times$     & Ours & Figs.~\ref{fig:register_knn}, \ref{fig:matched_posdep}, \ref{fig:matched_si}; Tabs.~\ref{tab:cls_comparison_app}, \ref{tab:retrieval_registers} \\
C2-HR & CRISP  & 625k & 8{,}192   & 2 & 2 & $\checkmark$ & $\checkmark$ & Ours & Tabs.~\ref{tab:seg_depth_registers}, \ref{tab:viewpoint_registers}, \ref{tab:soco_viewpoint_registers} \\
\midrule
D3    & DINOv2 & 125k & 131{,}072 & 0 & 0 & $\checkmark$ & $\times$     & Ours & Tabs.~\ref{tab:scaling_table}, \ref{tab:ablation_koleo_prototypes} \\
C3    & CRISP  & 125k & 8{,}192   & 2 & 0 & $\checkmark$ & $\times$     & Ours & Tabs.~\ref{tab:scaling_table}, \ref{tab:ablation_koleo_prototypes} \\
C3$'$ & CRISP  & 125k & 131{,}072 & 2 & 0 & $\checkmark$ & $\times$     & Ours & Tab.~\ref{tab:ablation_koleo_prototypes} (training collapses) \\
D4    & DINOv2 & 125k & 131{,}072 & 0 & 2 & $\times$     & $\times$     & Ours & Fig.~\ref{fig:unique-protos}; Tab.~\ref{tab:ablation_koleo_prototypes} \\
C4    & CRISP  & 125k & 131{,}072 & 2 & 0 & $\times$     & $\times$     & Ours & Fig.~\ref{fig:unique-protos}; Tab.~\ref{tab:ablation_koleo_prototypes} \\
\bottomrule
\end{tblr}
\end{table*}

\section{Experimental Details}
\label{app:experimental_details}
All evaluations keep the ViT-B/14 encoder frozen, and for the models we train, we evaluate the EMA teacher.
Image-level tasks use the class token, while dense prediction and correspondence use the final patch representations.
Table~\ref{tab:checkpoints} lists the checkpoint used for each result.
Protocols, hyperparameter grids and selection rules are identical for all models.

\subsection{Position Entanglement in Prototypes}
\label{app:position_heatmap}
\begin{figure*}[t]
    \centering
    \includegraphics[width=\linewidth]{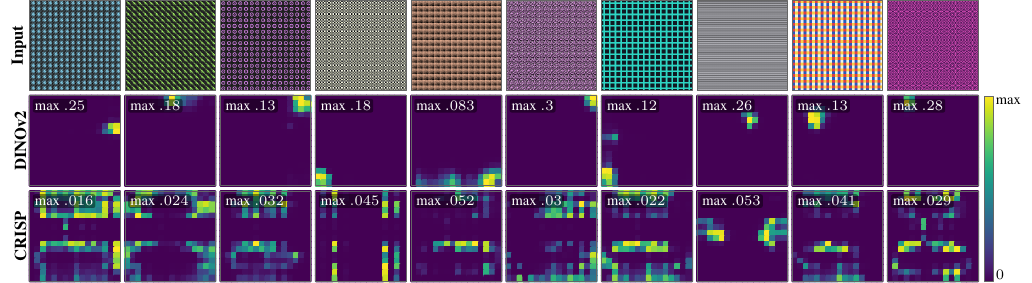}
    \caption{\textbf{Spatial distribution of prototype assignments.} For each input image and model, we select the prototype with the highest total assignment probability across patch locations. Each spatial distribution is normalized to sum to one. }
    \label{fig:pos_fig_app}
\end{figure*}

We analyze the pretrained DINOv2 model with $131{,}072$ prototypes and the pretrained CRISP model with $8{,}192$ prototypes on the ten diagnostic images shown in Figure~\ref{fig:pos_fig_app}.
Each image is $224\times224$ pixels and repeats a single $14\times14$ tile over the $16\times16$ patch grid, aligned with the patch boundaries, so that all $N=256$ patch tokens receive identical content.
For each patch position $i$, we apply the patch-level prototype head to the final patch representation and obtain assignment probabilities $p(k\given i)$ over prototypes $k$ through a softmax at the teacher temperature $\tau=0.07$.

\noindent\textbf{Prototype heatmaps.}
For each image, we rank prototypes by their total assignment mass $\sum_i p(k\given i)$ and show the highest-ranked prototypes: the top two in Figure~\ref{fig:pos_heatmaps} and the top one in Figures~\ref{fig:matched_heatmaps} and \ref{fig:pos_fig_app}.
Each heatmap shows the prototype's assignments normalized over positions,
\begin{equation}
    q_k(i)=\frac{p(k\given i)}{\sum_{j}p(k\given j)},
\end{equation}colored from zero to its own maximum.
A prototype assigned uniformly across the grid has $q_k(i)=1/256\approx0.004$ at every position.

\noindent\textbf{Normalized mutual information.}
To measure positional dependence across the whole vocabulary rather than for individual prototypes, we take the argmax assignment $\hat{k}_i=\arg\max_k p(k\given i)$ at every position and compute, per image,
\begin{equation}
\mathrm{NMI}=\frac{I(\hat{K};P)}{H(P)}=\frac{H(\hat{K})}{\log N},
\label{eq:nmi}
\end{equation}
where the patch position $P$ is uniform over the $N$ positions, so $H(P)=\log N$, and $I(\hat{K};P)=H(\hat{K})$ because the argmax assignment is a deterministic function of position.
$H(\hat{K})$ is the entropy of the empirical distribution of assigned prototypes over the grid.
NMI is therefore $0$ when all patches of an image are assigned to the same prototype and $1$ when every patch is assigned to a different prototype.
Argmax assignments make the score independent of the softmax temperature, and since both vocabularies contain more prototypes than there are patch positions, neither vocabulary bounds the attainable score.
We report the mean over the ten images.
Appendix~\ref{app:register_matched} repeats the measurement for two models with identical prototype vocabularies.

\subsection{Semantic Invariance Score}
\label{app:si_score}
\begin{figure}[tb]
    \centering
    \includegraphics[width=.24\linewidth]{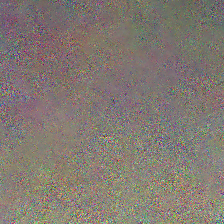}\hfill
    \includegraphics[width=.24\linewidth]{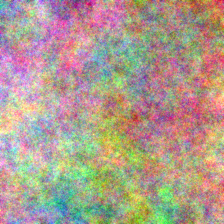}\hfill
    \includegraphics[width=.24\linewidth]{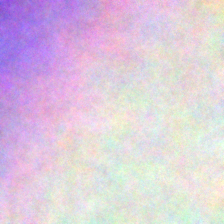}\hfill
    \includegraphics[width=.24\linewidth]{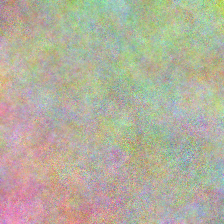}
    \caption{\textbf{Synthetic images.} Examples of the synthetic images without semantic content used to compute the Semantic Invariance score following \citepos{hjelkremtan2026suppressing} protocol.}
    \label{fig:synth_examples}
\end{figure}

Figure~\ref{fig:soap_4_maps} shows the response maps of the four principal components of the final patch representations with the highest Semantic Invariance (SI) scores~\citep{hjelkremtan2026suppressing}, which measure how similarly a component responds to natural images and to images without semantic content.
We compute the mean $\mu$ and the principal components $v_m$ of the patch representations on the ImageNet-1k training set at $224\times224$.
For an image $x$ with patch representations $z_i(x)$, the binary response of component $m$ at patch position $i$ indicates whether the patch representation has a positive projection onto $v_m$,
\begin{equation}
A_m(x,i)=\mathbf{1}\big[\langle z_i(x)-\mu,\,v_m\rangle>0\big]\in\{0,1\}.
\label{eq:si_response}
\end{equation}
We compute these responses on the ImageNet-1k validation images, $\mathcal{X}_{\mathrm{real}}$, and on synthetic images without semantic content, $\mathcal{X}_{\mathrm{syn}}$, which are constructed from a mixture of pink noise, modulated white noise and random low-frequency gradient fields to approximate the spatial-frequency statistics of natural images following \citepos{hjelkremtan2026suppressing} protocol (Figure~\ref{fig:synth_examples}).
For every component $m$ and patch position $i$, this gives the distributions of the binary response over the real and over the synthetic images,
\begin{equation}
\begin{aligned}
u_m(i)&=\big(\Pr_{x\sim\mathcal{X}_{\mathrm{real}}}[A_m(x,i)=a]\big)_{a\in\{0,1\}},\\
w_m(i)&=\big(\Pr_{x\sim\mathcal{X}_{\mathrm{syn}}}[A_m(x,i)=a]\big)_{a\in\{0,1\}},
\end{aligned}
\label{eq:si_dists}
\end{equation}
where each probability is the fraction of images with response $a$.
The SI score of component $m$ averages the agreement between the two distributions over the $N$ patch positions,
\begin{equation}
\mathrm{SI}_m=\frac{1}{N}\sum_{i=1}^{N}\frac{2\,\langle u_m(i),w_m(i)\rangle}{\|u_m(i)\|_2+\|w_m(i)\|_2}.
\label{eq:si}
\end{equation}
A component scores close to $1$ when its response at each position is consistent across images and identical for real and synthetic inputs.
Such a component is semantically invariant: its response is largely independent of semantic content, hence the name of the score.
When these activations additionally exhibit consistent spatial patterns, they provide evidence that the component encodes positional information. Components whose responses vary across images or differ between real and synthetic inputs receive lower scores, indicating weaker semantic invariance.

\subsection{Translation Robustness Experiment}
\label{app:translation_protocol}
We evaluate the 8,745 intra-category image pairs of SOCO~\citep{dunkel2026soco} with viewpoint annotations, comprising 59,326 SOC keypoint correspondences.

\noindent\textbf{Canvas and translations.}
Source and target images are resized once, preserving their aspect ratio, to fit a $420\times420$ content box ($30\times30$ patches) at the center of a $1260\times1260$ canvas ($90\times90$ patches) filled with the ImageNet mean color.
The source remains fixed, while the target is translated in eight directions, four axis-aligned and four diagonal, by $6$, $12$, $18$, $24$ and $30$ patches, corresponding to $20\%$ to $100\%$ of the content-box side.
All translations are whole multiples of the patch size, and the canvas margin equals the largest translation, so the target is never cropped or resampled and every condition contains the same pixels.
Diagonal translations move the target by $s/\sqrt{2}$ patches along each axis, rounded to whole patches, so that their displacement matches the axis-aligned translation $s$.
At the largest axis-aligned translation, the content box no longer overlaps its original position.
Keypoints are transformed with the same resizing and translation.

\noindent\textbf{Matching and evaluation.}
We extract the final patch representations of the full canvas, with the positional embeddings interpolated to the $90\times90$ grid.
Each source keypoint is represented by the feature of the patch containing it and matched against all patches of the target canvas by cosine similarity.
A prediction is correct under SOC if it lies within $0.1$ times the longer side of the target object's bounding box on the canvas from the target keypoint with the same semantic label.
We compute PCK per image pair and average it over pairs.
In Figure~\ref{fig:translation_b}, PCK is averaged over the four axis-aligned directions at each translation magnitude $s$, and $\Delta$PCK is the relative change $(\overline{\mathrm{PCK}}_s-\overline{\mathrm{PCK}}_0)/\overline{\mathrm{PCK}}_0$ in percent.
The shaded regions are $95\%$ percentile intervals from 2,000 bootstrap resamples of image pairs, shared across models and translation magnitudes.

\begin{figure*}[tb]
    \centering
    \includegraphics[width=\linewidth]{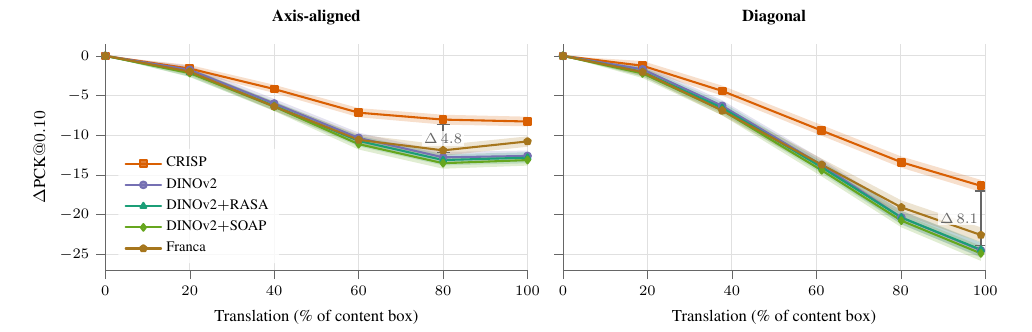}
    \caption{\textbf{Translation robustness across directions.} Relative change in SOC PCK@0.10 on SOCO as the target is increasingly translated over the canvas, averaged over the four axis-aligned directions (left, as in Figure~\ref{fig:translation_b}) and over the four diagonal directions (right). $\Delta$PCK is measured relative to each model's untranslated PCK, with values closer to zero indicating greater robustness to absolute position. }
    \label{fig:translation_ext}
\end{figure*}

\noindent\textbf{Absolute and directional results.}
Figure~\ref{fig:translation_ext} extends Figure~\ref{fig:translation_b} to all models and to the diagonal directions.
Table~\ref{tab:translation_abs} reports absolute PCK at each translation magnitude, averaged over the axis-aligned or over the diagonal directions, and Table~\ref{tab:translation_dir} reports PCK for each direction at the largest translation.
CRISP achieves the highest PCK in every condition.
Post-hoc suppression does not improve robustness to translation: RASA and SOAP slightly lower PCK at every translation magnitude.
Franca achieves higher PCK than DINOv2 and degrades less under translation, but its relative degradation at the largest translation remains larger than that of CRISP for both axis-aligned and diagonal directions.
Diagonal translations, which move the target toward the corners of the canvas, degrade all models more than axis-aligned translations of the same displacement, and the degradation is consistent across the individual directions within each group.

\begin{table}[tb]
\footnotesize
\setdiffwidthsat{\footnotesize}
\centering
\caption{\textbf{Absolute PCK under controlled translation.} SOC PCK@0.10 as the target is translated by $0$--$100\%$ of the content box, averaged over the four axis-aligned directions (as in Figure~\ref{fig:translation_b}) or the four diagonal directions. \textsc{Rel.} is the relative change at the largest translation in percent. Deltas are relative to DINOv2. All models are evaluated after high-resolution fine-tuning.}
\label{tab:translation_abs}
\resizebox{\linewidth}{!}{%
\begin{tblr}{
  colspec={l cccccc c},
  cells={font=\footnotesize},
  colsep=3pt,
  rowsep=1pt,
  stretch=0,
  column{8}={leftsep=8pt},
  row{8,14}={bg=highlight},
}
\toprule
& \SetCell[c=6]{c} \textsc{Translation (\% of content box)} & & & & & & \\
\cmidrule[lr]{2-7}
\textsc{Method} & 0 & 20 & 40 & 60 & 80 & 100 & \textsc{Rel.} \\
\midrule
\SetCell[c=8]{l} \textbf{Axis-aligned} & & & & & & & \\
\cmidrule[lr]{1-1}
DINOv2 & \valn{31.4} & \valn{30.9} & \valn{29.6} & \valn{28.2} & \valn{27.4} & \valn{27.5} & \valn{$-$12.6} \\
 + RASA & \val{31.1}{-0.3} & \val{30.5}{-0.4} & \val{29.2}{-0.4} & \val{27.8}{-0.4} & \val{27.1}{-0.3} & \val{27.1}{-0.4} & \valn{$-$12.8} \\
 + SOAP & \val{30.9}{-0.5} & \val{30.2}{-0.7} & \val{28.9}{-0.7} & \val{27.5}{-0.7} & \val{26.7}{-0.7} & \val{26.9}{-0.6} & \valn{$-$13.1} \\
Franca & \val{34.7}{3.3} & \val{34.0}{3.1} & \val{32.5}{2.9} & \val{31.1}{2.9} & \val{30.6}{3.2} & \val{31.0}{3.5} & \valn{$-$10.8} \\
CRISP & \val{\textbf{35.8}}{4.4} & \val{\textbf{35.2}}{4.3} & \val{\textbf{34.3}}{4.7} & \val{\textbf{33.2}}{5.0} & \val{\textbf{32.9}}{5.5} & \val{\textbf{32.8}}{5.3} & \valn{\textbf{$-$8.3}} \\
\SetCell[c=8]{l} \textbf{Diagonal} & & & & & & & \\
\cmidrule[lr]{1-1}
DINOv2 & \valn{31.4} & \valn{30.9} & \valn{29.5} & \valn{27.1} & \valn{25.0} & \valn{23.7} & \valn{$-$24.5} \\
 + RASA & \val{31.1}{-0.3} & \val{30.5}{-0.4} & \val{29.1}{-0.4} & \val{26.8}{-0.3} & \val{24.8}{-0.2} & \val{23.5}{-0.2} & \valn{$-$24.4} \\
 + SOAP & \val{30.9}{-0.5} & \val{30.2}{-0.7} & \val{28.8}{-0.7} & \val{26.5}{-0.6} & \val{24.5}{-0.5} & \val{23.2}{-0.5} & \valn{$-$24.9} \\
Franca & \val{34.7}{3.3} & \val{34.0}{3.1} & \val{32.3}{2.8} & \val{30.0}{2.9} & \val{28.1}{3.1} & \val{26.9}{3.2} & \valn{$-$22.6} \\
CRISP & \val{\textbf{35.8}}{4.4} & \val{\textbf{35.3}}{4.4} & \val{\textbf{34.2}}{4.7} & \val{\textbf{32.4}}{5.3} & \val{\textbf{31.0}}{6.0} & \val{\textbf{29.9}}{6.2} & \valn{\textbf{$-$16.4}} \\
\bottomrule
\end{tblr}
}
\end{table}

\begin{table}[tb]
\footnotesize
\centering
\caption{\textbf{PCK per translation direction.} SOC PCK@0.10 without translation (\textsc{None}) and at the largest translation ($100\%$ of the content box) in each direction.}
\label{tab:translation_dir}
\begin{tblr}{
  colspec={l c cccc cccc},
  cells={font=\footnotesize},
  colsep=2.5pt,
  rowsep=1pt,
  stretch=0,
  column{2}={rightsep=6pt},
  column{3}={leftsep=6pt},
  column{6}={rightsep=6pt},
  column{7}={leftsep=6pt},
  row{7}={bg=highlight},
}
\toprule
& & \SetCell[c=4]{c} \textsc{Axis-aligned} & & & & \SetCell[c=4]{c} \textsc{Diagonal} & & & \\
\cmidrule[lr]{3-6}
\cmidrule[lr]{7-10}
\textsc{Method} & \textsc{None} & $\leftarrow$ & $\rightarrow$ & $\uparrow$ & $\downarrow$ & $\nwarrow$ & $\nearrow$ & $\swarrow$ & $\searrow$ \\
\midrule
DINOv2 & 31.4 & 27.5 & 26.7 & 27.5 & 28.2 & 23.5 & 23.4 & 24.1 & 23.9 \\
 + RASA & 31.1 & 27.4 & 26.1 & 27.4 & 27.7 & 23.6 & 23.2 & 23.9 & 23.4 \\
 + SOAP & 30.9 & 27.0 & 26.0 & 26.9 & 27.5 & 23.0 & 23.0 & 23.7 & 23.2 \\
Franca & 34.7 & 30.9 & 29.2 & 32.0 & 31.9 & 26.9 & 26.6 & 27.1 & 27.0 \\
CRISP & \textbf{35.8} & \textbf{32.7} & \textbf{32.8} & \textbf{33.2} & \textbf{32.7} & \textbf{29.6} & \textbf{29.9} & \textbf{29.9} & \textbf{30.3} \\
\bottomrule
\end{tblr}
\end{table}

\subsection{Instance-level evaluations}

\subsubsection{Classification}
\noindent\textbf{Linear classification.}
We follow the linear evaluation protocol of DINOv2~\citep{oquab2024dinov2}.
Linear classifiers on the class tokens of the last one or four blocks, optionally concatenated with the average-pooled patch tokens, are trained with SGD for 10 epochs at batch size 1{,}024 and an input resolution of $224\times224$.
For each feature set, we train one classifier per learning rate in $\{10^{-5}, 2\times10^{-5}, 5\times10^{-5}, 10^{-4}, 2\times10^{-4}, 5\times10^{-4}, 10^{-3}, 2\times10^{-3}, 5\times10^{-3}, 10^{-2}, 2\times10^{-2}, 5\times10^{-2}, 10^{-1}\}$ and we report the highest validation top-1 accuracy over classifiers.
We evaluate on ImageNet-1k~\citep{deng2009imagenet}, iNaturalist 2018~\citep{vanhorn2018inaturalist} and iNaturalist 2021~\citep{vanhorn2021benchmarking}.

\noindent\textbf{$k$-NN classification.}
Following DINO~\citep{caron2021emerging}, we classify the ImageNet-1k validation images by weighted $k$-nearest-neighbor voting over the full training set.
Each image is resized to a short side of 256, center-cropped to $224\times224$ and represented by its L2-normalized class token.
Each of the $k$ training images with the highest cosine similarity $s$ to a query votes for its class with weight $\exp(s/0.07)$.
We evaluate $k\in\{10, 20, 100, 200\}$ and report the best $k$ for each model.

\noindent\textbf{Robustness.}
We apply the ImageNet-1k linear classifier selected on the ImageNet-1k validation set, without retraining, to ImageNet-ReaL~\citep{beyer2020are}, ImageNet-V2~\citep{recht2019do}, ImageNet-Sketch~\citep{wang2019learning}, ImageNet-A~\citep{hendrycks2021natural} and ImageNet-R~\citep{hendrycks2021many}, and report top-1 accuracy.

\subsubsection{Instance Recognition}
Each image is represented by its L2-normalized class token, and images are ranked by cosine similarity.
Images keep their aspect ratio and are downscaled, never upscaled, so that their longer side is at most 224 pixels for Oxford and Paris~\citep{radenovic2018revisiting} and at most 518 pixels for INSTRE~\citep{wang2015instre}, DeepFashion2~\citep{ge2019deepfashion2} and Met~\citep{ypsilantis2021met}.

\subsection{Dense Evaluations}
\subsubsection{Semantic Segmentation: In-Context}
We follow the Hummingbird protocol~\citep{balazevic2023towards} using the implementation of \citet{pariza2024hummingbird}.
Images are resized to $518\times518$ pixels ($37\times37$ patches), and the memory bank stores the final patch representations of all patches from one augmented pass over the training set, without subsampling.
Each validation patch is labeled from its nearest neighbors in the memory bank, and we report mIoU on the validation sets of Pascal VOC 2012 and ADE20K.

\subsubsection{Semantic Segmentation: Linear Probing}
We train a linear head, consisting of batch normalization followed by a $1\times1$ convolution, on the frozen final patch representations, without multi-scale feature concatenation.
The per-patch logits are bilinearly upsampled to the resolution of the ground-truth mask and trained with a pixel-wise cross-entropy loss.
Because linear-probe mIoU is sensitive to the optimizer step size, we tune the optimizer of the probe for every backbone, using the same grid and selection rule for all models.

Each head is trained for 40{,}000 iterations at batch size 16.
Training images are randomly resized, with the short side set to $518\cdot r$ for a ratio $r$ drawn uniformly from $[0.5, 2.0]$, the long side capped at $2072\cdot r$ and the aspect ratio kept, and cropped to $518\times518$ pixels ($37\times37$ patches), re-sampling the crop up to ten times while a single class covers more than $75\%$ of it.
The crops are then flipped horizontally with probability $0.5$ and photometrically distorted.
The learning rate is warmed up linearly over the first 1{,}000 iterations and then decays linearly in 50 steps of 800 iterations to $2\%$ of its base value.
We train one head for each of the 20 combinations of AdamW learning rate in $\{10^{-4}, 3\times10^{-4}, 10^{-3}, 3\times10^{-3}, 10^{-2}\}$ and weight decay in $\{0, 10^{-4}, 10^{-3}, 10^{-2}\}$, all from the same initialization.

Test images are resized to a short side of 518 pixels, with the long side capped at 2072, and segmented with a $518\times518$ sliding window at stride 259.
Each head is evaluated every 8{,}000 iterations, and we report the highest validation mIoU over the 20 configurations and five evaluation points.

\subsection{Depth Estimation}
We train a linear head, consisting of batch normalization followed by a $1\times1$ convolution, on the final patch representations, and predict depth as a weighted average over 256 uniformly spaced depth bins.
The head is trained with a scale-invariant logarithmic loss for 38{,}400 iterations at batch size 16, using AdamW with learning rate $3\times10^{-4}$ and weight decay $10^{-4}$, a one-cycle schedule with 12{,}800 warmup iterations, and gradient clipping at 35.
These optimization settings follow the public NYUv2 configuration of DINOv3~\citep{simeoni2025dinov3}, and we use them for both datasets.
Training uses random crops of $416\times544$ pixels on NYUv2~\citep{silberman2012indoor} and $352\times704$ pixels on KITTI~\citep{geiger2013vision}, and test images are processed at their native resolution, padded to multiples of 14.
The maximum depth is 10\,m on NYUv2 and 80\,m on KITTI.

\subsection{Correspondence}
\label{app:correspondence}
All correspondence benchmarks use the L2-normalized final patch representations and match each source keypoint to the target image by cosine similarity.
Images are resized to $798\times798$ pixels ($57\times57$ patches) for SPair-71k~\citep{min2019spair} and SOCO~\citep{dunkel2026soco}, and to $518\times518$ pixels for NAVI~\citep{jampani2023navi}.
On SPair-71k and SOCO, a prediction is correct if it lies within $0.1$ times the longer side of the target object's bounding box from the ground-truth keypoint (PCK@0.10).
On SPair-71k, we average the per-pair PCK over the pairs of each viewpoint-variation level.
On SOCO, we bin the pairs by the absolute azimuth difference between their two images into six $30^\circ$ bins and compute, within each bin, the mean over categories of the PCK pooled over each category's keypoints.
On NAVI, we report recall@2cm, stratified by the relative camera rotation between the two views.

\section{Ablations}
\label{app:proto_ablations}
Table~\ref{tab:ablation_koleo_prototypes} further examines how removing the positional incentive affects training stability and downstream performance under different prototype configurations.
As discussed in Section~\ref{sec:prototype_organization}, suppressing the positional component of teacher targets changes the optimization of the prototype space, leading to fewer distinct prototypes and suggesting that positional cues may provide stable anchors for prototype assignments.
This effect becomes particularly apparent when CRISP is trained with DINOv2's original vocabulary of $131{,}072$ prototypes and KoLeo regularization, where training collapses.

Disabling KoLeo restores stable training, with CRISP achieving performance comparable to DINOv2 under the same configuration.
However, this comes at the expense of instance-level discrimination: removing KoLeo reduces DINOv2's ImageNet-1k $k$-NN accuracy from $74.7\%$ to $71.9\%$.
Rather than sacrificing this regularization, we reduce the prototype vocabulary to $8{,}192$, which allows CRISP to train stably while retaining KoLeo.
This suggests that a large vocabulary is harder to optimize once the positional incentive is reduced, consistent with the lower prototype diversity observed in Figure~\ref{fig:unique-protos}.

The effect of this configuration also depends on training duration.
At 125k iterations, CRISP slightly trails DINOv2 in both $k$-NN accuracy and ADE20K segmentation, consistent with the hypothesis in Section~\ref{sec:prototype_organization} that positional cues facilitate masked patch prediction during early training.
After 625k iterations, however, CRISP surpasses DINOv2 on both benchmarks, as also shown in Table~\ref{tab:scaling_table}.
These results support the interpretation that positional information provides useful shortcuts during early optimization, but that reducing reliance on these shortcuts can benefit representation learning with sufficient pretraining.
The 125k- and 625k-iteration models are trained independently with their respective schedules (Appendix~\ref{app:impl_pretraining}).
Appendix~\ref{app:register_matched} additionally examines the comparison under matched prototype and register configurations.

\begin{table}[t]
    \centering
    \caption{Ablation on the KoLeo regularizer, training length, and number of prototypes. We report top-1 $k$-NN accuracy on ImageNet-1k and in-context mIoU for semantic segmentation on ADE20k. -- denotes a run whose training collapsed.}
    \label{tab:ablation_koleo_prototypes}
    \resizebox{\linewidth}{!}{%
    \begin{tblr}{
        colspec={lcrrcc},
        row{1}={font=\bfseries},
        row{8}={bg=highlight},
        stretch=0,
        colsep=4pt,
        rowsep=2pt,
    }
        \toprule
        Model & KoLeo & Iterations & \#\,Prototypes & IN1k & ADE20k \\
        \midrule
        DINOv2 & $\times$ & 125k & 131{,}072 & 71.9 & 27.1 \\
        CRISP  & $\times$ & 125k & 131{,}072 & 71.5 & 27.7 \\
        \midrule
        DINOv2  & $\checkmark$   & 125k & 131{,}072 & 74.7  &  26.8 \\
        CRISP  & $\checkmark$   & 125k & 131{,}072 & --   & --   \\
        CRISP  & $\checkmark$   & 125k &   8{,}192 & 74.1 & 26.0 \\
        \midrule
        DINOv2 & $\checkmark$  & 625k & 131{,}072        & 77.4 & 29.4 \\
        CRISP  & $\checkmark$   & 625k & 8{,}192        & \textbf{79.0} & \textbf{31.4} \\
        \bottomrule
    \end{tblr}
    }
\end{table}

\section{Additional Results}

\subsection{Generalization to CAPI}
\label{app:capi}
\begin{table}[tb]
\footnotesize
\setdiffwidths
\centering
\caption{\textbf{CAPI with and without CRISP.} Both models are ViT-B/16 encoders pretrained on ImageNet-21k for 100k iterations. CAPI uses position-wise Sinkhorn--Knopp normalization, which CAPI+CRISP replaces with CRISP. SOCO reports PCK@0.10 over all image pairs, in-context segmentation reports mIoU, and $k$-NN uses average-pooled patch representations. Deltas are relative to CAPI.}
\label{tab:capi_main}
\begin{tblr}{
  colspec={ll cc},
  stretch=0,
  colsep=4pt,
  rowsep=1pt,
}
\toprule
\textsc{Benchmark} & \textsc{Metric} & \textsc{CAPI} & \textsc{CAPI+CRISP} \\
\midrule
SPair-71k         & PCK@0.10   & 26.0 & \val{\textbf{31.6}}{5.6} \\
SOCO CC           & PCK@0.10   & 47.1 & \val{\textbf{52.0}}{4.9} \\
SOCO SOC          & PCK@0.10   & 36.1 & \val{\textbf{40.8}}{4.7} \\
SOCO Cross-SOC    & PCK@0.10   & 29.8 & \val{\textbf{34.7}}{4.9} \\
NAVI              & Recall@2cm & \textbf{40.8} & \val{40.6}{-0.2} \\
\midrule
In-context VOC    & mIoU       & \textbf{64.6} & \val{64.0}{-0.6} \\
In-context ADE20K & mIoU       & \textbf{26.2} & \val{25.0}{-1.2} \\
\midrule
ImageNet-1k $k$-NN & Top-1     & \textbf{48.0} & \val{47.1}{-0.9} \\
\bottomrule
\end{tblr}
\end{table}

\begin{table}[tb]
\footnotesize
\setdiffwidths
\centering
\caption{\textbf{CAPI correspondence across viewpoint changes.} SPair-71k and SOCO SOC report PCK@0.10 and NAVI recall@2cm; viewpoint variation increases from top to bottom within each benchmark. SOCO and NAVI bins are viewpoint angle ranges in degrees. Deltas are relative to CAPI.}
\label{tab:capi_viewpoint}
\begin{tblr}{
  colspec={ll cc},
  stretch=0,
  colsep=4pt,
  rowsep=1pt,
}
\toprule
\textsc{Benchmark} & \textsc{Viewpoint} & \textsc{CAPI} & \textsc{CAPI+CRISP} \\
\midrule
SPair-71k & \textsc{vp0} & 30.0 & \val{\textbf{36.7}}{6.7} \\
          & \textsc{vp1} & 21.4 & \val{\textbf{25.9}}{4.5} \\
          & \textsc{vp2} & 20.3 & \val{\textbf{23.3}}{3.0} \\
\midrule
SOCO SOC  & 0--30    & 50.4 & \val{\textbf{57.4}}{7.0} \\
          & 30--60   & 35.4 & \val{\textbf{40.4}}{5.0} \\
          & 60--90   & 24.6 & \val{\textbf{27.2}}{2.6} \\
          & 90--120  & 18.4 & \val{\textbf{19.3}}{0.9} \\
          & 120--150 & 18.4 & \val{\textbf{19.5}}{1.1} \\
          & 150--180 & 19.0 & \val{\textbf{19.9}}{0.9} \\
\midrule
NAVI      & 0--30    & 91.3 & \val{\textbf{92.1}}{0.8} \\
          & 30--60   & 59.7 & \val{\textbf{60.4}}{0.7} \\
          & 60--90   & \textbf{28.7} & \val{28.5}{-0.2} \\
          & 90--120  & \textbf{16.8} & \val{15.4}{-1.4} \\
\bottomrule
\end{tblr}
\end{table}

CRISP only modifies the teacher patch representations from which the patch-level targets are constructed (Equation~\eqref{eq:semantic-token}), and is therefore not tied to DINOv2.
We examine whether the same intervention transfers to CAPI~\citep{darcet2025cluster}, a pure masked image modeling framework that, unlike DINOv2, processes only visible patches in the student encoder.
A separate cross-attention predictor uses masked tokens as queries to attend to the encoded visible patches and predict their corresponding prototype assignments, obtained by online clustering of EMA teacher representations.

CAPI already addresses positional shortcuts through a modification of the Sinkhorn--Knopp (SK) normalization.
\citet{darcet2025cluster} observed that standard SK can lead to positional collapse, where positional information dominates the patch representations and, in extreme cases, the model learns to predict patch locations rather than visual content.
To mitigate this, they propose applying SK separately at each patch position (position-wise SK), balancing prototype assignments across spatial locations and preventing the observed collapse.
However, \citet{hjelkremtan2026suppressing} show that CAPI still exhibits prominent positional artifacts in its principal components, and that suppressing these artifacts post-hoc using SOAP improves downstream performance.
These findings suggest that while position-wise SK mitigates positional collapse, it does not fully eliminate positional entanglement in the learned representations.

We investigate whether CRISP can serve as an alternative to this balancing of prototype assignments.
To this end, we disable position-wise SK, apply standard Sinkhorn--Knopp normalization, and instead suppress the positional subspace learned by the coordinate registers from the teacher patch representations before they are assigned to prototypes.
This experiment extends the evaluation of CRISP to a second framework and does not introduce a new method.

\noindent\textbf{Setup.}
Both models use a ViT-B/16 encoder with a six-block predictor and are pretrained on ImageNet-21k for 100k iterations at a global batch size of 16{,}384, with $224\times224$ crops, inverse block masking with a masking ratio of $0.65$, 16{,}384 prototypes and 16 registers.
Prediction subsampling trades gradient variance for efficiency, and the CAPI authors note that the default of predicting a random $5\%$ of the masked patches is too low.\footnote{See \url{https://github.com/facebookresearch/capi/issues/11\#issuecomment-2768366395}.}
Since we train with the short 100k-iteration ablation schedule of \citet{darcet2025cluster}, we supervise all masked patches in both models.

The CAPI baseline uses position-wise SK.
CAPI+CRISP disables it and uses the first two of the 16 registers as coordinate registers, so that both models have the same number of registers, and all other settings are identical.
Since the CAPI student encodes only the visible patches, which cover a different region in each image, we regress the patch coordinates from the positional coefficients without per-image standardization, which would remove their absolute offset.

We evaluate both models with the protocols in Appendix~\ref{app:experimental_details}, with input resolutions adapted to the patch size of 16 and, since CAPI has no class token, average-pooled patch representations for $k$-NN classification.

\noindent\textbf{Downstream performance.}
Table~\ref{tab:capi_main} shows that CRISP consistently improves semantic correspondence across SPair-71k and all three SOCO tasks, with gains extending to both concept-level and instance-specific matching. These improvements come with largely unchanged geometric correspondence on NAVI, while in-context segmentation and $k$-NN classification exhibit modest declines.

Examining correspondence across viewpoint differences (Table~\ref{tab:capi_viewpoint}) reveals that the semantic improvements persist across all evaluated viewpoint bins, with the largest gains occurring for closely aligned views and gradually diminishing as viewpoint differences increase. On NAVI, the effect is less pronounced, with slight improvements under small viewpoint differences and minor degradations under larger ones.

\begin{figure}[tb]
    \centering
    \includegraphics[width=\linewidth]{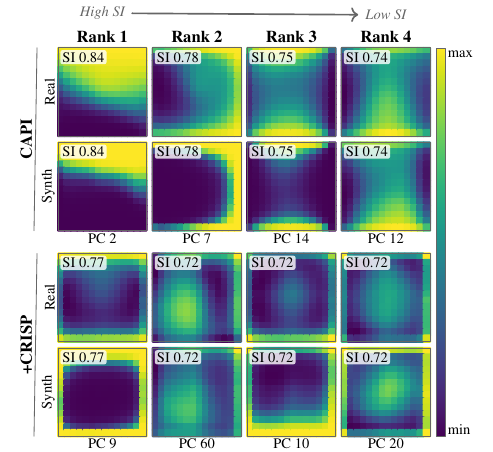}
    \caption{\textbf{Semantic Invariance for CAPI.} Response maps of the four principal components with the highest SI scores on ImageNet-1k (Real) and synthetic (Synth) inputs for CAPI and CAPI+CRISP.}
    \label{fig:capi_si}
\end{figure}

\noindent\textbf{Positional artifacts.}
Figure~\ref{fig:capi_si} repeats the Semantic Invariance analysis for both models.
For CAPI, the component with the highest SI score ($0.84$) is the second principal component, whose response forms a top-to-bottom gradient that is nearly identical for real and synthetic inputs, indicating a content-independent positional direction among the dominant directions of the representation.
For CAPI+CRISP, the highest SI score is lower ($0.77$) and belongs to the ninth principal component, whose response mainly highlights the image border.
Spatially structured components therefore remain in CAPI+CRISP, but strongly position-dependent variation is less prominent among its leading principal components.
SI scores and PCA ranks characterize the prominence of positional artifacts, not the total amount of positional information retained in the representation.

\noindent\textbf{Discussion.}
CRISP can thus be integrated into CAPI as an alternative to position-wise SK.
The resulting representations exhibit less prominent positional artifacts according to the SI analysis, and semantic correspondence improves consistently.
The benefits are task-dependent, however: NAVI remains approximately unchanged, and in-context segmentation and $k$-NN classification decrease moderately.

\end{document}